%% file: main.tex
\documentclass[10pt,twocolumn,letterpaper]{article}
\usepackage[pagenumbers]{cvpr}
\input{preamble}
\usepackage{fontawesome5}

\definecolor{cvprblue}{rgb}{0.21,0.49,0.74}
\usepackage[pagebackref,breaklinks,colorlinks,allcolors=cvprblue]{hyperref}

\title{Worlds at Anchor: Consistent Multi-Agent World Generation with 3D Anchors}

\author{
Woonho Ko \quad Minjun Kim \quad Hyun-kyu Ko \quad
Younghyun Kim \quad Woojeong Baek \quad
Eunbyung Park\textsuperscript{\(\dagger\)}\\[0.5em]
Yonsei University\\[0.3em]
{
\small \url{https://kowoonho.github.io/Worlds-at-Anchor/}}
}

\begin{document}
\twocolumn[{%
    \renewcommand{\twocolumn}[1][]{#1}
    \maketitle

    \begin{minipage}{\textwidth}
        \centering
        \includegraphics[width=\linewidth]{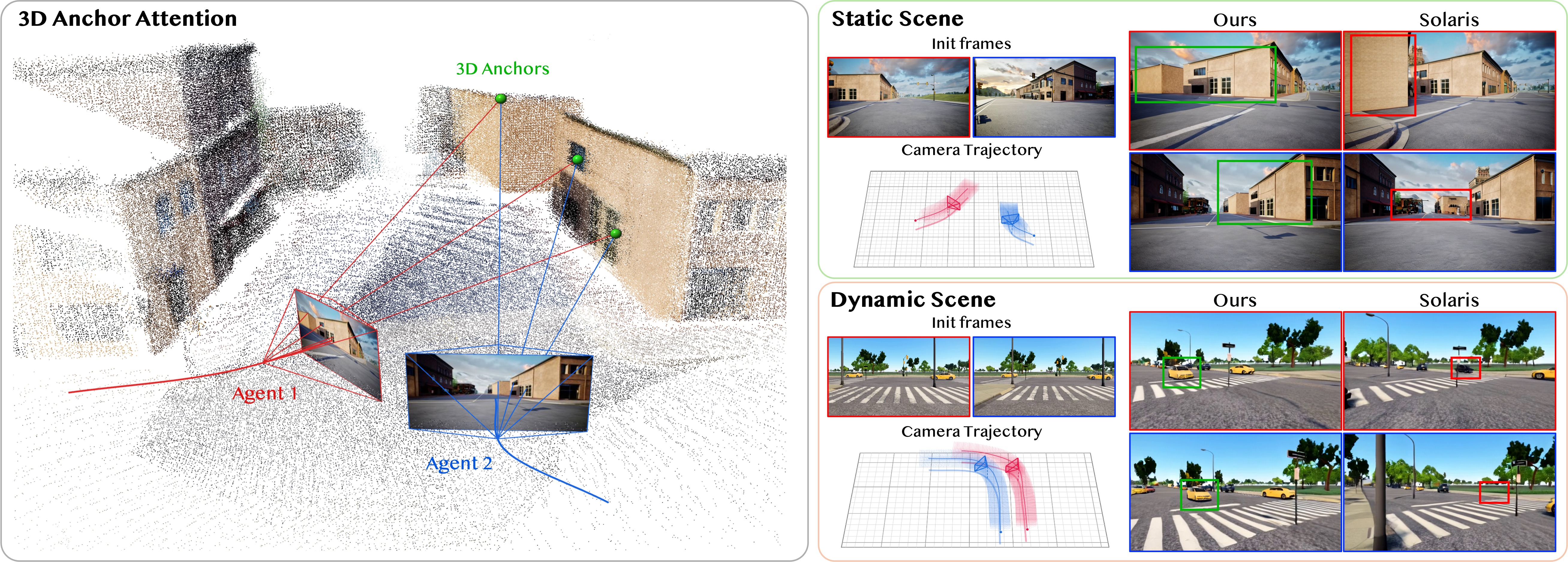}
        \captionof{figure}{
            \textbf{Multi-agent video generation with 3D Anchor Attention.}
            Shared 3D anchors connect corresponding tokens across agents.
            Given initial frames and camera trajectories, our model
            improves scene consistency over Solaris in static and
            dynamic scenes.
        }
        \label{fig:teaser}
    \end{minipage}

    \vspace{1em}
}]

\begingroup
    \renewcommand{\thefootnote}{\fnsymbol{footnote}}
    \footnotetext[2]{Corresponding author.}
\endgroup

\input{sec/0_abstract}

\input{sec/1_intro}
\input{sec/2_related_works}

\input{sec/3_method}

\input{sec/4_experiments}

\input{sec/5_conclusion}

\section*{LLM Usage Statement}
We used ChatGPT (OpenAI) and Claude (Anthropic) to assist
with language editing, manuscript feedback, literature
discovery, discussions of research ideas, and figure preparation.
All suggestions and generated content were reviewed by the
authors, who take full responsibility for the final content.

{
    \small
    \bibliographystyle{ieeenat_fullname}
    \bibliography{main}
}

\appendix
\input{sec/X_suppl}
\clearpage

\end{document}

%% file: preamble.tex
\usepackage{amsmath, amssymb, booktabs, multirow, algorithm, algpseudocode}

%% file: sec/0_abstract.tex
\begin{abstract}
Multi-agent video world models generate future observations for agents moving through a shared environment.
A central challenge is maintaining scene consistency across agents, especially when generating regions not visible in their initial frames.
Existing approaches share information across agents but leave spatial correspondences between their video tokens largely implicit.
We propose a multi-agent video world model with \textit{3D Anchor Attention}, which uses shared 3D anchors to guide information exchange across agents according to scene geometry.
These anchors gather features from video tokens and share them across agents for consistent scene generation.
We sample anchors along target camera rays and refine uncertain anchor depths along each ray during generation, aligning anchors with scene surfaces to connect video tokens corresponding to the same scene locations across agents.
We collect two-agent video datasets for static and dynamic scenes and introduce \textit{SharedScene-Bench} for evaluating cross-agent scene consistency.
Experiments show that our model outperforms prior multi-agent video world models in scene consistency across both static and dynamic scenes, while achieving superior visual quality in static scenes.
\end{abstract}

%% file: sec/1_intro.tex
\section{Introduction}
\label{sec:intro}

Video generation models have made substantial progress in recent years, producing increasingly realistic videos with coherent motion over time~\cite{yang2025cogvideox, wu2025hunyuanvideo, wan2025wan, hacohen2024ltx}.
Building on the strong visual and temporal priors learned by these models, recent work has developed video world models that predict how an agent's observations evolve as it acts and moves through an environment~\cite{zhu2025aether,huang2025vid2world, valevski2025diffusion}.
By simulating the consequences of possible actions, these world models can support planning and decision-making~\cite{yang2023learning, du2024video}.
Most prior work focuses on the single-agent setting, where the model follows one agent's trajectory and generates the scene from its evolving point of view~\cite{xiao2026worldmem, li2025hunyuan, bar2025navigation, guo2025mineworld, yu2025context}.

Multi-agent video world models jointly generate future observations for multiple agents following different trajectories through a shared environment~\cite{savva2026solaris,liu2026gamma,wu2026multiworld, zhu2026shareverse,sun2026prisma}.
Each trajectory reveals a different part of the environment, and the agents' views may overlap as they move.
When this happens, the generated views should depict the same scene with consistent content and spatial structure.
The model must therefore generate plausible videos along each agent's trajectory while maintaining scene consistency across agents.
This is challenging because each agent observes only part of the scene, yet what is generated in one video constrains how the same region appears in another.

Recent approaches encourage scene consistency by sharing information across agents during generation~\cite{savva2026solaris,hu2026metaworld,liu2026gamma,wu2026multiworld}.
These methods exchange information through learned interactions between agents' video features or shared scene representations.
However, spatial correspondences between the agents' video tokens remain largely implicit, leaving the model to infer which tokens correspond to the same scene locations.
This can lead to inconsistent content and spatial structure across agents when generating views of the same region.
To explicitly guide information sharing about the same scene locations, we connect video tokens across views through a common spatial reference.

In this paper, we propose a multi-agent video world model with \textit{3D Anchor Attention}, which provides this common spatial reference through shared 3D anchors.
Each anchor connects video tokens across agents through its projections into their views.
During generation, it gathers features from tokens near its projected locations and shares its aggregated feature with these tokens.
This allows information from one agent's video to guide what other agents generate in the regions where the same anchors are projected, encouraging scene consistency.
To place these anchors, we introduce \textit{Anchor Sampling}, which samples anchors in regions visible in the agents' input frames, as well as regions not visible in either those frames.
Since the scene geometry in these unseen regions is unknown before generation, anchors sampled there may not initially lie on scene surfaces.
To align these anchors with scene surfaces, our \textit{Anchor Refinement} progressively adjusts their positions during generation, improving spatial correspondences across agents.

To train our multi-agent video world model, we collect a dataset of static scenes using Unreal Engine 5 (UE5) and a dataset of dynamic scenes using Valdrada~\cite{turkcan2026valdrada}, an urban simulator with moving vehicles and pedestrians.
Both datasets contain paired RGB videos and camera poses from two agents following independent trajectories through a shared environment.
We also introduce \textit{SharedScene-Bench} to evaluate scene consistency across agents on new trajectories in static and dynamic environments.
The benchmark covers five different types of trajectory that differ in how the two agents move and where they look.
We evaluate scene consistency and visual quality separately in each setting, comparing our model with existing multi-agent video world models.
Ablation studies further assess the effectiveness of the proposed components.
Our key contributions are summarized as follows:
\begin{itemize}
    \item We propose \textit{3D Anchor Attention}, which guides information exchange through shared 3D anchors to promote scene consistency across agents.
    \item We introduce \textit{Anchor Sampling} to cover observed and unobserved regions and \textit{Anchor Refinement} to align anchors with scene surfaces during generation.
    \item We collect two-agent video datasets for static and dynamic scenes and introduce \textit{SharedScene-Bench} to evaluate cross-agent scene consistency in both settings.
\end{itemize}

\begin{figure*}[t]
    \centering
    \includegraphics[width=\textwidth]{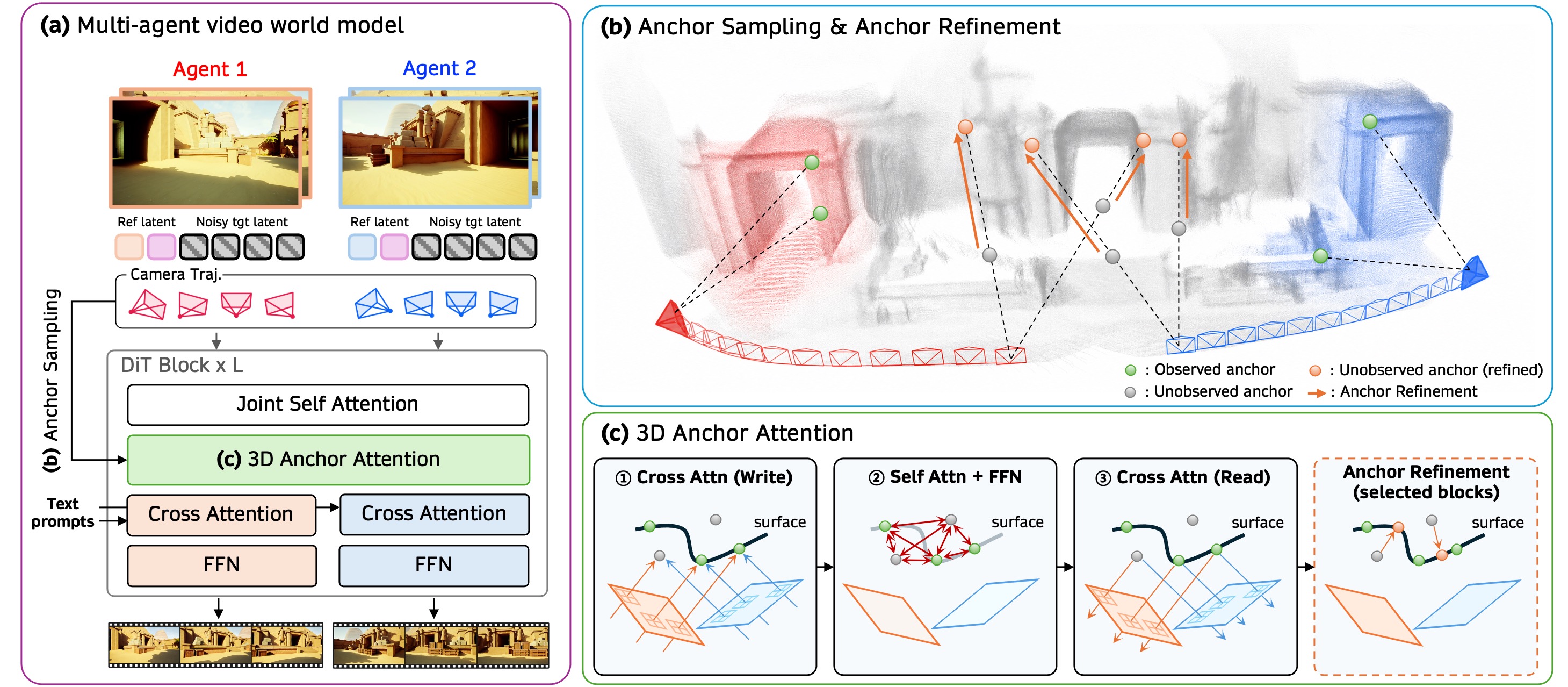}
    \caption{
    \textbf{Overview of our multi-agent video world model.}
    \textbf{(a)} Our model jointly generates agents' future frames from reference frames, camera trajectories, and text prompts, with 3D Anchor Attention in each DiT block.
    \textbf{(b)} Observed anchors (green) lie on estimated visible surfaces and remain fixed.
    Unobserved anchors (gray) are sampled along target camera rays and refined toward scene surfaces (orange).
    \textbf{(c)} 3D Anchor Attention exchanges information across agents through shared anchors: video-to-anchor cross-attention gathers features (\emph{write}), self-attention and an FFN update them, and anchor-to-video cross-attention returns them to video tokens (\emph{read}).
    At selected blocks, a refinement head updates unobserved anchor depths along their source rays using anchor features.
}
    \label{fig:overview}
\end{figure*}

%% file: sec/2_related_works.tex
\section{Related works}
\label{sec:related works}

\subsection{Video World Models}
Video world models predict future observations conditioned on an agent's actions or camera motion.
Action-conditioned approaches enable interactive environment simulation by generating future frames in response to explicit or learned latent actions~\cite{bruce2024genie,che2025gamegen,he2025matrix, alonso2024diffusion}.
Camera-conditioned approaches generate videos along specified camera trajectories, allowing direct control over the viewpoint as it moves through a scene~\cite{he2025cameractrl,ren2025gen3c,team2026advancing,wang2024motionctrl}.

Multi-agent video world models extend this setting to multiple agents, aiming to maintain scene consistency across agents' generated frames.
Existing approaches enable information exchange across agents through joint self-attention over their video tokens or frame-wise cross-attention between generation streams~\cite{savva2026solaris,hu2026metaworld}.
Relative camera poses can also guide attention between agents' views to encourage scene consistency~\cite{sun2026prisma}.
Other approaches use learned hub tokens to aggregate and share features across agents~\cite{liu2026gamma}.
Generation can also be conditioned on shared features extracted from multi-view observations~\cite{wu2026multiworld} or a shared memory of past observations~\cite{chung2026multi}.
While prior methods rely on implicit interactions across agents, our method uses shared 3D anchors to explicitly guide information exchange based on scene geometry.

\subsection{Geometry-Guided Generation}
Geometric information has been used to improve consistency across views in image and video generation~\cite{chan2023generative,yu2024viewcrafter}.
Some approaches use known pixel correspondences to guide information exchange between views~\cite{tang2023mvdiffusion}.
Others use epipolar constraints to gather features along corresponding epipolar lines~\cite{xu2024camco,huang2024epidiff,kuang2024collaborative}.
Another line of work aggregates multi-view features in shared 3D volumes and uses them to guide generation in each view~\cite{liu2024syncdreamer, yang2024consistnet}.
Our method uses shared 3D anchors to guide information exchange across agents, promoting consistent generation of regions not visible in their initial frames.

%% file: sec/3_method.tex
\section{Method}
\label{sec:method}

We jointly generate the future observations of $N$ agents moving through a shared environment.
Fig.~\ref{fig:overview} provides an overview of our framework.
We generate the rollouts autoregressively, one chunk at a time.
For each chunk, \emph{reference frames} comprise (i) the agents' initial frames of that chunk $I_0 = \{I_0^{(n)}\}_{n=1}^{N}$, (ii) the first frames of their entire rollouts, and (iii) selected history frames.
We refer to the future frames to be generated within the chunk as \emph{target frames}.

For each agent $n$, we represent reference and target frames as latents $z_{\mathrm{ref}}^{(n)}$ and $z^{(n)}$, respectively, using a pretrained VAE.
Their corresponding camera poses are denoted by $P_{\mathrm{ref}}^{(n)}$ and $P^{(n)}$, and the agent's text prompt by $c^{(n)}$.
We omit agent indices when referring to all agents collectively, e.g., $z = \{z^{(n)}\}_{n=1}^{N}$, and similarly for $z_{\mathrm{ref}}$, $P_{\mathrm{ref}}$, $P$, and $c$.
We model the joint conditional distribution as follows,
\begin{equation}
\label{eq:joint_distribution}
p_{\theta}\!\left(z \mid z_{\mathrm{ref}}, P_{\mathrm{ref}}, P, c\right),
\end{equation}
and decode the generated target latents into RGB frames using the VAE decoder.

\subsection{Multi-Agent Video Generation}
\label{sec:multi_agent_gen}

We use flow matching~\cite{lipman2022flow} with a diffusion transformer (DiT)~\cite{peebles2023scalable, vaswani2017attention} backbone to jointly generate the agents' target latents.
The model uses reference frames as visual context, while camera poses and text prompts guide the viewpoints and content of the generated videos, respectively.

\paragraph{Reference conditioning.}
The visual references consist of the current chunk's initial frames $I_0$, the first frames of the entire rollouts, and selected history frames.
To select the history frames, we pool all agents' past frames and choose those whose camera frustums overlap most with those of the target frames.
We concatenate all agents' reference and noisy target latent tokens into a single sequence along the token dimension and feed it to the DiT.

\paragraph{Camera and prompt conditioning.}
We express all reference and target camera poses relative to the camera pose of the first agent's initial frame $I_0^{(1)}$ in the current chunk.
Learnable camera adapters project these poses to the DiT hidden dimension and inject the resulting features into the corresponding tokens' query and key features.
Text prompts are encoded and injected via cross-attention~\cite{rombach2022high}.

\paragraph{Joint generation and rollout.}
As shown in Fig.~\hyperref[fig:overview]{\ref*{fig:overview}(a)}, joint self-attention within each DiT block processes all agents' target tokens together with the reference tokens.
\textit{3D Anchor Attention} then uses shared 3D anchors to guide information exchange across the target frames and the current chunk's initial frames $I_0$.
Text cross-attention and a feed-forward network (FFN) operate independently on each agent's token stream.
After each chunk, we add the generated frames and their poses to the shared history pool and use each agent's final frame as the initial frame for the next chunk.

\begin{figure}[t]
    \centering
    \includegraphics[width=\columnwidth]{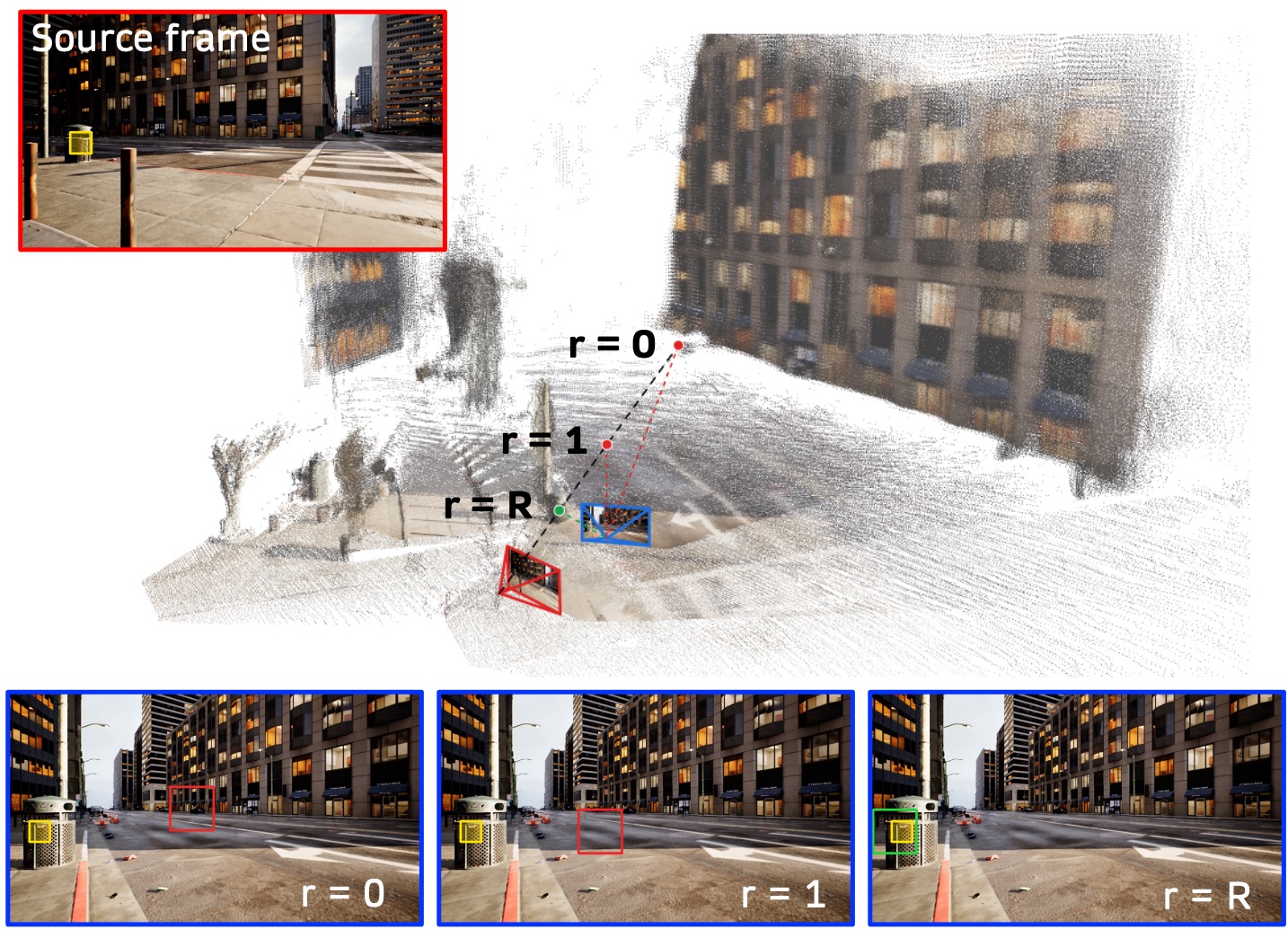}
    \caption{
        \textbf{Visualization of anchor refinement.}
        Top: an unobserved anchor moves along its source ray toward the scene surface ($r=0,1,R$).
        Bottom: its projection in another agent's frame aligns with the corresponding region (yellow).
        Red boxes mark the projections at $r = 0,1$; the green box marks the final one.
    }
    \label{fig:anchor_refine}
\end{figure}

\begin{figure*}[t]
    \centering
    \includegraphics[width=0.9\textwidth]{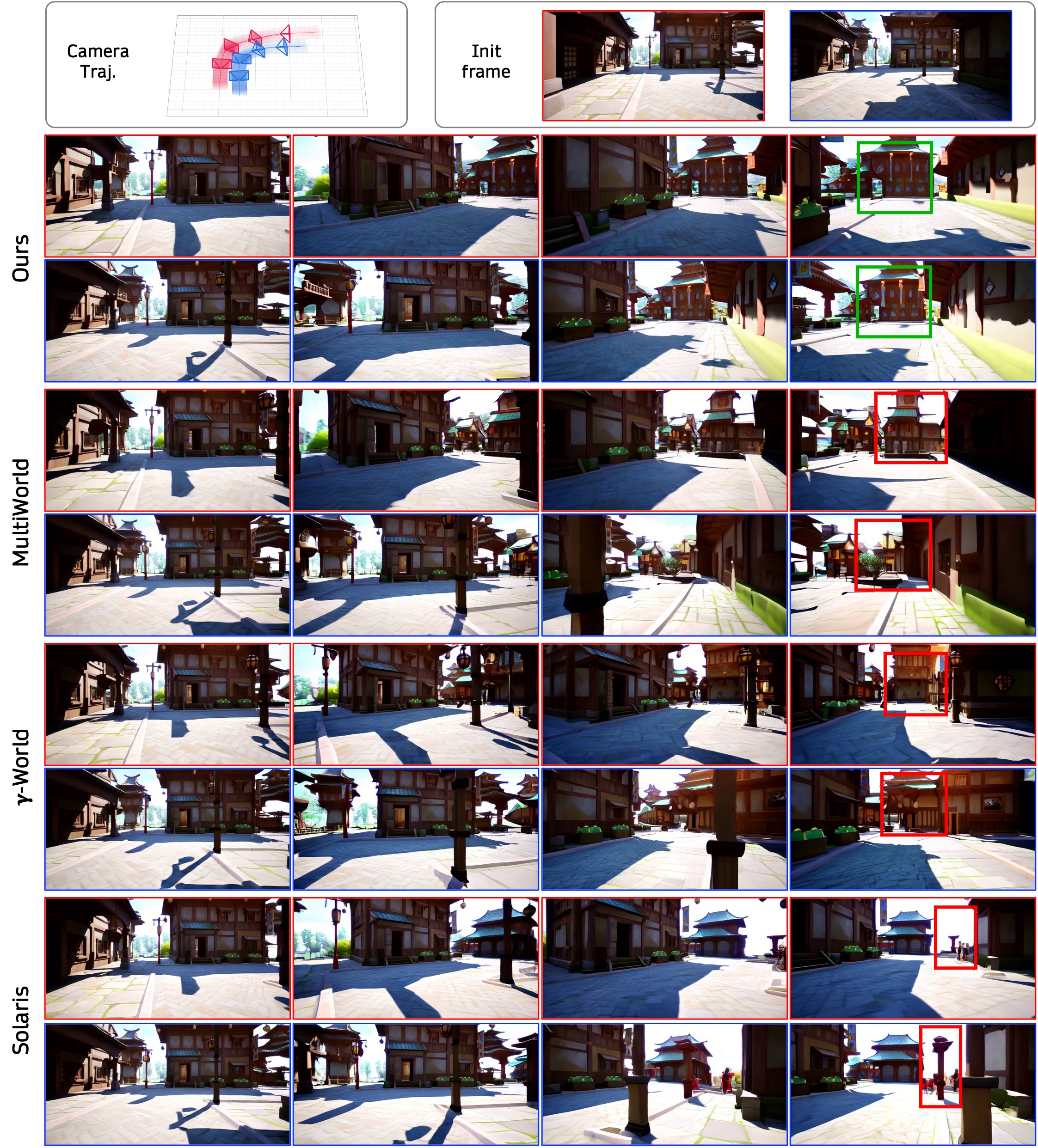}
    \caption{
        \textbf{Qualitative comparison on \textit{SharedScene-Bench}.}
        Top: initial frames and camera trajectories, with thicker camera poses marking the frames shown below.
        Red and blue borders distinguish agents; time progresses from left to right.
        Our method maintains scene consistency across agents in previously unobserved regions (green boxes), where baselines show discrepancies (red boxes).
    }
    \label{fig:quali1}
\end{figure*}

\subsection{3D Anchor Attention}
\label{sec:shared_anchor_attn}

3D Anchor Attention exchanges information across the target frames and the current chunk's initial frames $I_0$ through $K$ anchors shared by all agents:
\begin{equation}
\label{eq:anchor_set}
\mathcal{A} = \{(p_k,h_k)\}_{k=1}^{K},
\end{equation}
where $p_k \in \mathbb{R}^3$ is an anchor's position and $h_k \in \mathbb{R}^{d_a}$ its latent feature.
We omit superscripts in Eq.~\ref{eq:anchor_set} for brevity and define the corresponding indices as needed below.

Within each DiT block, the module sequentially performs video-to-anchor cross-attention (write), anchor processing, and anchor-to-video cross-attention (read), as shown in Fig.~\hyperref[fig:overview]{\ref*{fig:overview}(c)}.
We initialize each anchor feature as $h_k^0 = q + \mathrm{PE}(p_k^{(0)}) + e_k$, where $p_k^{(0)}$ denotes the initial position of anchor $k$.
Here, $q$ is a learnable embedding, $\mathrm{PE}$ encodes the 3D position, and $e_k$ distinguishes observed and unobserved anchors.
\textit{Anchor Sampling} determines the initial positions and types (Sec.~\ref{sec:anchor_sample}), while the features are updated across successive DiT blocks.

\paragraph{Projection-based connectivity.}
Using the current anchor positions, we project each anchor into the target and initial frames whose camera frustums contain it and connect it to the $2 \times 2$ video tokens surrounding each projection.
Let $\mathcal{N}(k)$ denote the video tokens connected to anchor $k$, and $\mathcal{M}(j)$ the anchors connected to target video token $j$.
In the $\ell$-th DiT block, we denote the feature of video token $j$ after joint self-attention by $x_j^\ell$ and the incoming feature of anchor $k$ from the previous block by $h_k^{\ell-1}$.

\paragraph{Video-to-anchor (write).}
Each anchor gathers information from its connected video tokens, using its feature as the query and video features as keys and values:
\begin{equation}
\label{eq:anchor_write}
\widetilde{h}_k^\ell
=
h_k^{\ell-1}
+
\operatorname{CA}_{\mathrm{write}}
\left(
h_k^{\ell-1},
X_{\mathcal{N}(k)}^\ell
\right),
\end{equation}
where $X_{\mathcal{N}(k)}^\ell = \{x_j^\ell \mid j \in \mathcal{N}(k)\}$
and $\operatorname{CA}(Q,X)$ denotes cross-attention that projects
$Q$ into queries and $X$ into keys and values.

\paragraph{Anchor processing.}
The anchors exchange the gathered information through self-attention, followed by an FFN.
With $\widetilde{H}^\ell = \{\widetilde{h}_k^\ell\}_{k=1}^{K}$, we compute
\begin{equation}
\label{eq:anchor_processing}
\begin{aligned}
\widehat{H}^\ell
&= \widetilde{H}^\ell
+ \operatorname{SA}(\widetilde{H}^\ell), \\
H^\ell
&= \widehat{H}^\ell
+ \operatorname{FFN}(\widehat{H}^\ell).
\end{aligned}
\end{equation}
Here, $\operatorname{SA}$ denotes self-attention with 3D rotary positional encoding (RoPE)~\cite{su2024roformer, heo2024rotary} applied to queries and keys using the current anchor positions.
The resulting features are denoted by $H^\ell = \{h_k^\ell\}_{k=1}^{K}$.

\paragraph{Anchor-to-video (read).}
Each target video token retrieves information from its connected anchors, using a query projected from its feature and keys and values projected from the updated anchor features:
\begin{equation}
\label{eq:anchor_read}
\widetilde{x}_j^\ell
=
x_j^\ell
+
\operatorname{CA}_{\mathrm{read}}
\left(
x_j^\ell,
H_{\mathcal{M}(j)}^\ell
\right),
\end{equation}
where $H_{\mathcal{M}(j)}^\ell = \{h_k^\ell \mid k \in \mathcal{M}(j)\}$.

\begin{table*}[t]
    \centering
    \small
    \setlength{\tabcolsep}{2pt}
    \caption{
        \textbf{Quantitative comparison on \textit{SharedScene-Bench}
        in static and dynamic scenes.}
        All baselines are adapted to the same backbone and input setting.
        Best and second-best results within each setting are highlighted in bold and underlined, respectively.
        Arrows indicate whether higher or lower values are better.
    }
    \label{tab:main_results}
    \resizebox{\textwidth}{!}{%
    \begin{tabular}{@{}l*{10}{c}|*{10}{c}@{}}
        \toprule
        & \multicolumn{10}{c|}{\textbf{Static scenes}}
        & \multicolumn{10}{c}{\textbf{Dynamic scenes}} \\
        \cmidrule(lr){2-11}
        \cmidrule(lr){12-21}

        & \multicolumn{3}{c}{\footnotesize Scene consistency}
        & \multicolumn{2}{c}{\footnotesize Camera control}
        & \multicolumn{2}{c}{\footnotesize Visual quality}
        & \multicolumn{3}{c|}{\footnotesize Fidelity}
        & \multicolumn{3}{c}{\footnotesize Scene consistency}
        & \multicolumn{2}{c}{\footnotesize Camera control}
        & \multicolumn{2}{c}{\footnotesize Visual quality}
        & \multicolumn{3}{c}{\footnotesize Fidelity} \\
        \cmidrule(lr){2-4}
        \cmidrule(lr){5-6}
        \cmidrule(lr){7-8}
        \cmidrule(lr){9-11}
        \cmidrule(lr){12-14}
        \cmidrule(lr){15-16}
        \cmidrule(lr){17-18}
        \cmidrule(lr){19-21}

        Method
        & TSED $\uparrow$
        & MEt3R $\downarrow$
        & RPE $\downarrow$
        & Rot. $\downarrow$
        & Trans. $\downarrow$
        & FVD $\downarrow$
        & FID $\downarrow$
        & PSNR $\uparrow$
        & SSIM $\uparrow$
        & LPIPS $\downarrow$
        & TSED $\uparrow$
        & MEt3R $\downarrow$
        & RPE $\downarrow$
        & Rot. $\downarrow$
        & Trans. $\downarrow$
        & FVD $\downarrow$
        & FID $\downarrow$
        & PSNR $\uparrow$
        & SSIM $\uparrow$
        & LPIPS $\downarrow$ \\
        \midrule

        Solaris~\cite{savva2026solaris}
        & \underline{0.277} & \underline{0.379} & 0.432
        & \underline{0.989} & 3.643
        & 93.69 & 17.82
        & 11.99 & 0.336 & 0.474
        & \underline{0.403} & \underline{0.271} & \textbf{0.366}
        & 1.003 & 2.633
        & 71.78 & 12.84
        & 13.30 & 0.417 & 0.395 \\

        $\gamma$-World~\cite{liu2026gamma}
        & 0.154 & 0.432 & 0.449
        & 1.051 & 3.692
        & 97.77 & 19.16
        & 11.98 & 0.334 & 0.480
        & 0.127 & 0.355 & 0.369
        & 1.036 & 2.916
        & 69.31 & 12.62
        & 12.66 & 0.395 & 0.430 \\

        MultiWorld~\cite{wu2026multiworld}
        & 0.182 & 0.401 & \underline{0.431}
        & 1.042 & \underline{1.718}
        & \underline{75.38} & \underline{16.49}
        & \underline{12.70} & \underline{0.360} & \underline{0.440}
        & 0.213 & 0.315 & 0.400
        & \underline{0.916} & \underline{1.311}
        & \textbf{56.59} & \textbf{11.56}
        & \underline{14.29} & \underline{0.452} & \underline{0.334} \\
        \midrule

        Ours
        & \textbf{0.742} & \textbf{0.297} & \textbf{0.380}
        & \textbf{0.495} & \textbf{0.790}
        & \textbf{67.00} & \textbf{15.69}
        & \textbf{14.70} & \textbf{0.439} & \textbf{0.339}
        & \textbf{0.822} & \textbf{0.246} & \underline{0.367}
        & \textbf{0.412} & \textbf{0.778}
        & \underline{58.55} & \underline{11.62}
        & \textbf{16.31} & \textbf{0.541} & \textbf{0.250} \\
        \bottomrule
    \end{tabular}%
    }
\end{table*}

\subsection{Anchor Sampling}
\label{sec:anchor_sample}

At the start of each chunk, we construct observed and unobserved anchor sets, $\mathcal{A}_{\mathrm{obs}}$ and $\mathcal{A}_{\mathrm{unobs}}$, as shown in Fig.~\hyperref[fig:overview]{\ref*{fig:overview}(b)}.
Their union forms $\mathcal{A}$, with $K = K_{\mathrm{obs}} + K_{\mathrm{unobs}}$.

\paragraph{Observed anchors.}
We use a pretrained 3D geometry model~\cite{keetha2026mapanything} to estimate depth maps from each agent's $I_0$, and backproject these into the shared 3D coordinate.  We retain anchor candidate coordinates within the sampling depth range and select $K_{\mathrm{obs}}$ anchors using farthest point sampling~\cite{qi2017pointnet++} with depth-normalized distances to cover diverse scene regions with a limited number of anchors.
Their positions remain fixed throughout generation.

\paragraph{Unobserved anchors.}
To extend coverage beyond the geometry observed in the initial frames $I_0$, we generate candidates at $16$ logarithmically spaced depths along camera rays passing through token centers in each agent's target frames.
Using the depth maps estimated from $I_0$, we remove candidates lying in free space between the corresponding camera centers and estimated surfaces, as well as those close to observed anchors.
From the remaining candidate set $\mathcal C_{\mathrm{valid}}$, we select $K_{\mathrm{unobs}}$ anchors using the target camera poses $P$:
\begin{equation}
\label{eq:anchor_sample}
\mathcal A_{\mathrm{unobs}}
=
\operatorname{GreedySample}
\bigl(
\mathcal C_{\mathrm{valid}},
P;
K_{\mathrm{unobs}}
\bigr).
\end{equation}
This greedy sampling mechanism favors candidates that project into more token regions across target frames of all agents, ranking them by the sum of the corresponding region weights.
After each selection, we reduce the weights of the regions onto which the selected anchor projects, lowering the priority of remaining candidates that project into the same regions.
We select at most one anchor per source ray.
Further details on candidate removal and the sampling procedure are provided in the supplementary material.

\subsection{Anchor Refinement}
\label{sec:anchor_refine}

The sampled positions of unobserved anchors may deviate from scene surfaces, causing their projections to connect video tokens from different scene locations.
We refine these positions along their source rays at selected DiT blocks using features from 3D Anchor Attention.
Note that we only refine unobserved anchors' positions while observed anchor positions remain fixed.

The position of each unobserved anchor after $r$ refinement stages is parameterized by its source ray and depth:
\begin{equation}
\label{eq:anchor_ray}
p_k^{(r)} = o_k + \rho_k^{(r)} d_k,
\qquad r=0,\ldots,R,
\end{equation}
where $r=0$ corresponds to the sampled anchor's initial state.
Here, $o_k$ is the source camera center and $d_k$ is the ray direction with a unit $z$-component in source camera coordinates.
Thus, $\rho_k^{(r)}$ represents camera-axis depth.
Adjusting this depth moves the anchor along its source ray while preserving its projection in the source frame.
Fig.~\ref{fig:anchor_refine} illustrates an anchor's alignment with the scene surface and its projection with the corresponding region in another agent's frame.

At stage $r$ in DiT block $\ell_r$, a stage-specific two-layer MLP predicts a log-depth offset $\Delta u_k^{(r)}$.
Its inputs are the anchor feature $h_k^{\ell_r}$ from 3D Anchor Attention, the source token feature $s_k^{(r)}$, the current log-depth $u_k^{(r-1)} = \log \rho_k^{(r-1)}$, and the diffusion noise-level embedding $e_\sigma$.
Here, the source token is the video token whose camera ray was used to sample anchor $k$.
We update the log-depth as
\begin{equation}
\label{eq:anchor_depth_update}
u_k^{(r)} = u_k^{(r-1)} + \Delta u_k^{(r)}.
\end{equation}
We recover $\rho_k^{(r)} = \exp(u_k^{(r)})$ and update the anchor's position using Eq.~\ref{eq:anchor_ray}.

In subsequent DiT blocks, 3D Anchor Attention uses the updated positions for anchor--token connections and 3D RoPE in anchor self-attention.
At each denoising forward pass, refinement restarts from the sampled initial depths.
We supervise every refinement stage during training (Sec.~\ref{sec:training_obj}).

\subsection{Training Objectives}
\label{sec:training_obj}

We jointly optimize video generation and anchor refinement using a flow-matching objective and an auxiliary depth loss.

\paragraph{Video generation.}
For the target latents $z$ of all agents, we construct noisy latents
$z_\sigma = (1-\sigma)z + \sigma\epsilon$,
where $\epsilon \sim \mathcal{N}(0,\mathbf{I})$ and $\sigma \in [0,1]$ is the noise level.
With conditioning inputs $y = (z_{\mathrm{ref}}, P_{\mathrm{ref}}, P, c)$,
we train the DiT to predict the velocity $\epsilon-z$:
\begin{equation}
\label{eq:flow_loss}
\mathcal{L}_{\mathrm{flow}}
=
\mathbb{E}_{z,y,\epsilon,\sigma}
\left[
w(\sigma)
\left\|
v_\theta(z_\sigma,\sigma;y)-(\epsilon-z)
\right\|_2^2
\right],
\end{equation}
where $w(\sigma)$ is the noise-level-dependent loss weight.

\paragraph{Anchor depth supervision.}
We use MapAnything~\cite{keetha2026mapanything} to estimate depth from the training target frames and obtain a depth target $\rho_k^\ast$ at each unobserved anchor's source token location.
We supervise the predicted log-depth at every refinement stage using
\begin{equation}
\label{eq:depth_loss}
\mathcal{L}_{\mathrm{depth}}
=
\frac{1}{R K_{\mathrm{unobs}}}
\sum_{r=1}^{R}
\sum_{k=1}^{K_{\mathrm{unobs}}}
\left|
u_k^{(r)}-\log \rho_k^\ast
\right|.
\end{equation}
This loss encourages unobserved anchors to move toward the estimated surfaces along their source rays.
Target-frame depth estimates are used only for training supervision.

\paragraph{Joint objective.}
The overall objective is
\begin{equation}
\label{eq:total_loss}
\mathcal{L}
=
\mathcal{L}_{\mathrm{flow}}
+
\lambda_{\mathrm{depth}}\mathcal{L}_{\mathrm{depth}},
\end{equation}
where we set $\lambda_{\mathrm{depth}} = 0.1$ in all experiments.

%% file: sec/4_experiments.tex
\section{Experiments}
\label{sec:experiments}

\subsection{Experimental Setup}
\label{sec:experimental_setup}

\begin{figure*}[t]
    \centering
    \includegraphics[width=\textwidth]{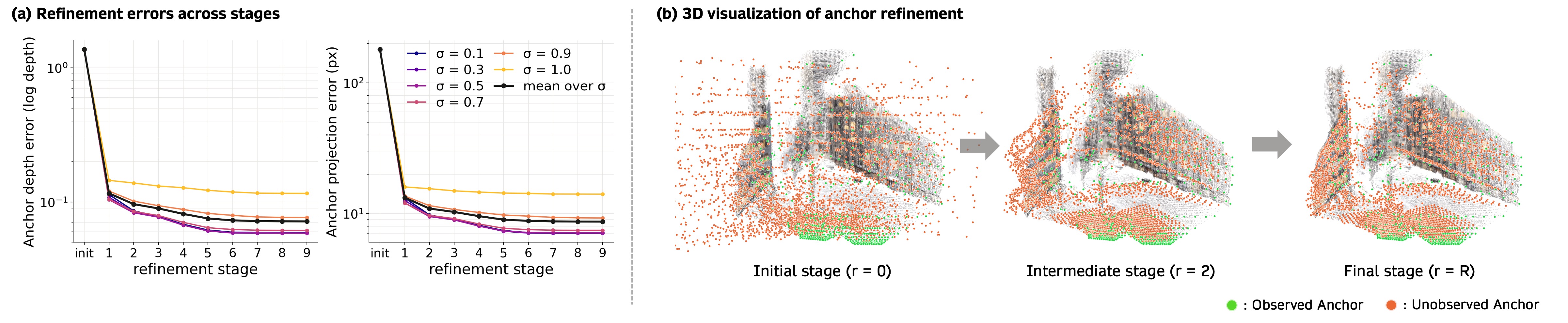}
    \caption{
        \textbf{Analysis of anchor refinement.}
        \textbf{(a)} Log-depth and projection errors decrease over refinement stages at all noise levels $\sigma$, with the largest reduction at the first refinement stage.
        Projection errors are measured in pixels, and black curves show the mean over noise levels.
        \textbf{(b)} Anchor positions at the initial ($r=0$), intermediate ($r=2$), and final ($r=R$) stages.
        Unobserved anchors (orange) progressively move toward scene surfaces, while observed anchors (green) remain fixed.
    }
    \label{fig:anchor_refinement}
\end{figure*}

\paragraph{Datasets and benchmark.}
We collect paired RGB videos and camera poses from two agents following independent trajectories through static scenes in UE5 and dynamic urban scenes with moving vehicles and pedestrians in Valdrada~\cite{turkcan2026valdrada}.
The training datasets contain $4.58$ million frames from $20$ UE5 maps and $2.90$ million frames from Valdrada.
We also introduce \textit{SharedScene-Bench} to evaluate scene consistency across agents on new trajectories in both static and dynamic environments.
The benchmark covers five different types of trajectory: (i) view convergence, (ii) synchronized panning, (iii) one-sided alignment, (iv) opposing views, and (v) transient overlap.
It comprises $126$ static evaluation cases in UE5 and $100$ dynamic evaluation cases in Valdrada.
We evaluate scene consistency and visual quality separately in the static and dynamic settings.
Further details on dataset collection and benchmark construction are provided in the supplementary material.

\paragraph{Implementation details.}
We use Wan 2.2 TI2V-5B~\cite{wan2025wan} as the video generation backbone.
All experiments involve two agents.
For each evaluation case, we start from a single given frame per agent and autoregressively generate $145$-frame rollouts in chunks of $49$ frames at a resolution of $320 \times 576$.
The reference frames include $4$ shared history frames per chunk.
For the first chunk, all reference frames for each agent are copies of its given initial frame.
With a total batch size of $8$, we train our model for $100{,}000$ steps on the static dataset and fine-tune it for another $50{,}000$ steps on the dynamic dataset, using the respective checkpoints for evaluation.
Each chunk uses $K_{\mathrm{obs}}=512$ observed anchors and $K_{\mathrm{unobs}}=1024$ unobserved anchors, with refinement applied after every third DiT block through block $27$, yielding $R=9$ stages.

\paragraph{Baselines.}
We compare our model with Solaris~\cite{savva2026solaris}, $\gamma$-world~\cite{liu2026gamma}, and MultiWorld~\cite{wu2026multiworld}.
We adapt all three to our dataset and camera-conditioned setting.
All methods use the same video backbone, reference frames, camera poses, text prompts, and training and inference settings.

\paragraph{Evaluation metrics.}
We evaluate cross-agent scene consistency using TSED~\cite{yu2023long}, MEt3R~\cite{asim2025met3r}, and reprojection error (RPE)~\cite{wu2026geometry}.
TSED measures epipolar consistency under the given camera poses, MEt3R compares dense features aligned via estimated 3D geometry, and RPE measures reprojection consistency using poses and geometry reconstructed from generated videos.
We evaluate camera control using rotation and translation errors between estimated and target camera poses, and image and video quality using FID~\cite{heusel2017gans} and FVD~\cite{unterthiner2018towards}, respectively.
We measure frame fidelity against ground-truth videos using PSNR, SSIM~\cite{wang2004image}, and LPIPS~\cite{zhang2018unreasonable}.
Further implementation details, baseline adaptations, and evaluation protocols are provided in the supplementary material.

\subsection{Results}
\label{sec:results}

\paragraph{Quantitative comparisons.}
Table~\ref{tab:main_results} compares methods on \textit{SharedScene-Bench} in static and dynamic scenes.
Our model achieves the highest TSED and lowest MEt3R in both settings, indicating better scene consistency across agents.
It also achieves the lowest RPE in static scenes and competitive RPE in dynamic scenes, reflecting strong geometric consistency.
Beyond scene consistency, our model follows target camera trajectories more accurately in both settings, with better visual quality in static scenes and competitive quality in dynamic scenes.
It further achieves the best frame fidelity in both settings, indicating closer agreement with ground-truth videos.

\paragraph{Qualitative comparisons.}
Fig.~\ref{fig:quali1} compares videos generated by different methods given the same initial frames and camera trajectories.
As the agents move and reveal regions not visible in their initial frames, the baselines generate inconsistent scene structures across agents (red boxes).
Our method generates consistent structures across viewpoints in these newly revealed regions (green boxes), demonstrating improved scene consistency beyond the initially observed regions.
These results highlight our model's ability to maintain scene consistency across agents even when generating previously unseen regions.

\begin{figure}[t]
    \centering
    \includegraphics[width=\columnwidth]{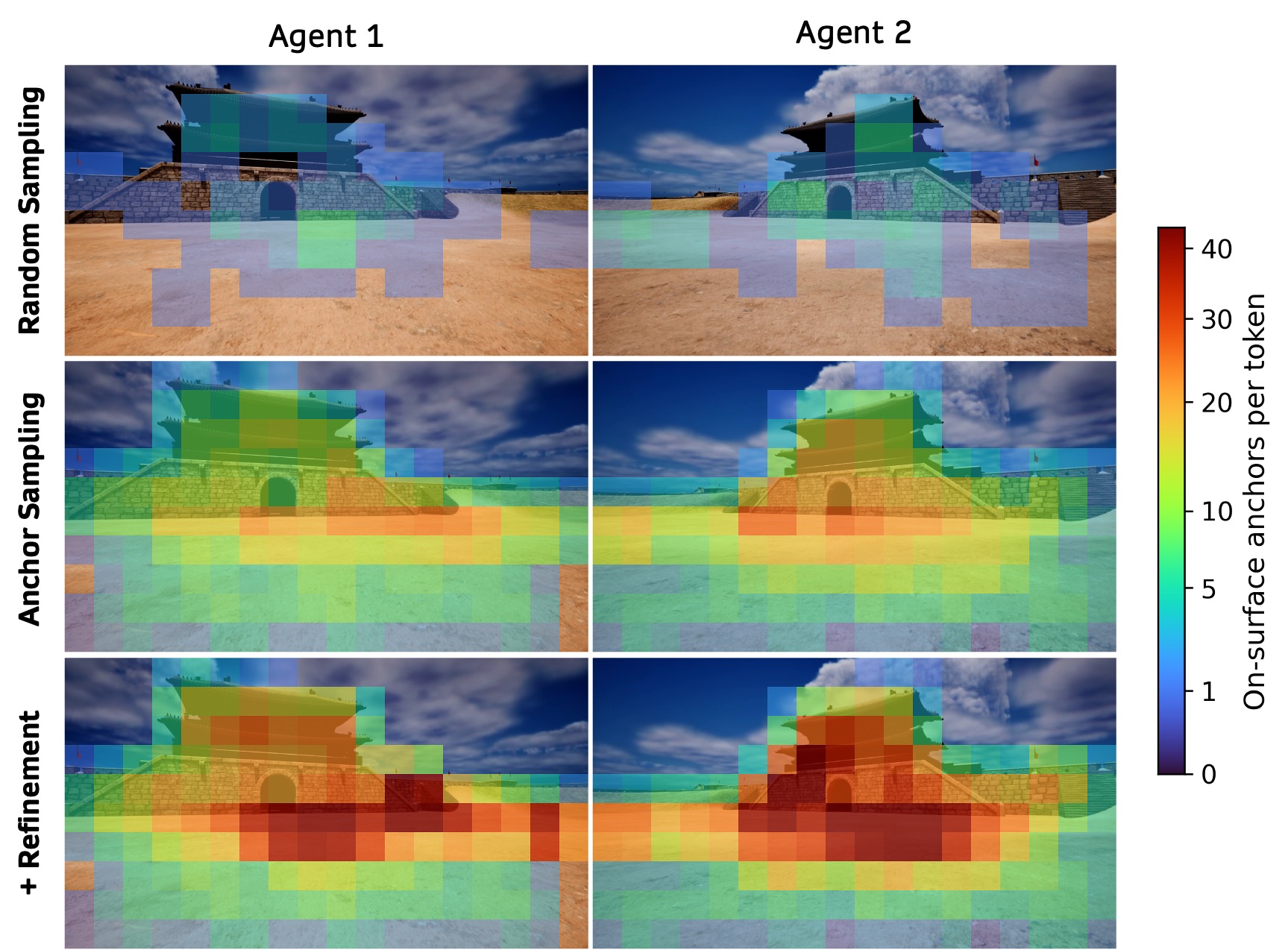}
    \caption{
        \textbf{Effect of anchor sampling and refinement.}
        Top to bottom: random sampling, proposed anchor sampling, and with refinement.
        Colors show the number of on-surface anchors connected to each video token.
        Proposed sampling broadens token coverage, while refinement increases on-surface connections.
    }
    \label{fig:token_heatmap}
\end{figure}

\subsection{Analysis}
\label{sec:analysis}
\paragraph{Anchor Sampling.}
Fig.~\ref{fig:token_heatmap} compares random sampling, our proposed \textit{Anchor Sampling} (Sec.~\ref{sec:anchor_sample}), and subsequent \textit{Anchor Refinement} (Sec.~\ref{sec:anchor_refine}) using the same total number of anchors.
For random sampling, we place all anchors at random depths along camera rays from the target frames.
The heatmaps show the number of connected anchors aligned with visible scene surfaces at each video token.
Random sampling leaves many tokens with few or no such anchors.
Our proposed \textit{Anchor Sampling} provides broader coverage of the gate and surrounding ground, supported by observed anchors initialized from the depth of the initial frames.
\textit{Anchor refinement} further increases the number of anchors aligned with these surfaces in both agents' frames.
This comparison illustrates how sampling and refinement provide spatially distributed anchors aligned with scene geometry, supporting information exchange across agents.

\paragraph{Anchor Refinement.}
We evaluate the log-depth and projection errors of unobserved anchors across refinement stages on validation samples at different noise levels.
Log-depth error measures the absolute difference between anchor and surface depths in log space.
Projection error measures the pixel distance between an anchor and its corresponding surface point after projection into another agent's frame.
At each noise level, we perform a single forward pass and average the errors over validation samples.
As shown in Fig.~\hyperref[fig:anchor_refinement]{\ref*{fig:anchor_refinement}(a)}, both errors decrease over refinement stages at all noise levels, with the largest reduction at the first refinement stage and smaller improvements thereafter.
Larger residual errors remain at $\sigma=1.0$.
Fig.~\hyperref[fig:anchor_refinement]{\ref*{fig:anchor_refinement}(b)} further shows that unobserved anchors progressively move toward scene surfaces.
These results suggest that refinement helps 3D Anchor Attention connect video tokens corresponding to the same scene locations across agents.

\begin{table}[t]
    \centering
    \footnotesize
    \setlength{\tabcolsep}{2pt}
    \caption{
        \textbf{Ablation study on static scenes in \textit{SharedScene-Bench}.}
        All variants are evaluated at $50{,}000$ training steps.
        Top: components are added progressively to the joint self-attention baseline.
        Bottom: unobserved anchor counts vary with $K_{\mathrm{obs}} = 512$ in the full model.
        Best and second-best results per block are bold and underlined, respectively.
    }
    \label{tab:ablation}
    \resizebox{\columnwidth}{!}{
    \begin{tabular}{@{}l*{6}{c}@{}}
        \toprule
        & \multicolumn{2}{c}{Scene consistency}
        & \multicolumn{2}{c}{Visual quality}
        & \multicolumn{2}{c}{Fidelity} \\
        \cmidrule(lr){2-3}
        \cmidrule(lr){4-5}
        \cmidrule(lr){6-7}
        Variant
        & TSED $\uparrow$
        & MEt3R $\downarrow$
        & FVD $\downarrow$
        & FID $\downarrow$
        & PSNR $\uparrow$
        & LPIPS $\downarrow$ \\
        \midrule
        \multicolumn{7}{l}{\textit{Component ablation}} \\
        \addlinespace[2pt]
        Joint-only (Solaris~\cite{savva2026solaris})
        & 0.280 & 0.372 & 96.86 & 17.56 & 11.74 & 0.490 \\
        + 3D Anchor Attention
        & 0.519 & 0.339 & 69.32 & 16.82 & 13.66 & 0.389 \\
        + Greedy sampling (Unobserved)
        & 0.529 & 0.331
        & \underline{66.45} & \underline{16.54}
        & 13.55 & 0.396 \\
        + Observed Anchors
        & \underline{0.634}
        & \underline{0.316}
        & \textbf{63.80}
        & 17.18
        & \underline{14.07}
        & \underline{0.371} \\
        + Anchor Refinement (Ours)
        & \textbf{0.672}
        & \textbf{0.301}
        & 68.19
        & \textbf{16.31}
        & \textbf{14.46}
        & \textbf{0.357} \\
        \midrule
        \multicolumn{7}{l}{\textit{Anchor count ablation}} \\
        \addlinespace[2pt]
        $K_{\mathrm{unobs}} = 512$
        & 0.601
        & 0.314
        & 70.40
        & \textbf{16.30}
        & \underline{14.38}
        & \underline{0.358} \\
        $K_{\mathrm{unobs}} = 1024$ (Ours)
        & \textbf{0.672}
        & \textbf{0.301}
        & \textbf{68.19}
        & \underline{16.31}
        & \textbf{14.46}
        & \textbf{0.357} \\
        $K_{\mathrm{unobs}} = 2048$
        & \underline{0.649}
        & \underline{0.309}
        & \underline{70.38}
        & 17.18
        & 14.35
        & 0.359 \\
        \bottomrule
    \end{tabular}
    }
\end{table}

\subsection{Ablation Studies}
\label{sec:ablation}

\paragraph{Component Ablation.}
Table~\ref{tab:ablation} evaluates our components by progressively extending the joint self-attention baseline used in Solaris~\cite{savva2026solaris}.
We first add 3D Anchor Attention with $1536$ randomly sampled unobserved anchors and then replace random sampling with our greedy sampling strategy, keeping the anchor count unchanged.
We next replace $512$ unobserved anchors with observed anchors, resulting in $K_{\mathrm{unobs}} = 1024$ and $K_{\mathrm{obs}} = 512$, and finally enable anchor refinement.
Each successive component improves scene consistency, as reflected by higher TSED and lower MEt3R.
The full model outperforms the joint-only baseline across all reported metrics.
Compared with the variant without refinement, anchor refinement also yields higher PSNR, lower LPIPS, and lower FID, although FVD increases.

\paragraph{Number of Anchors.}
Using the full model, we vary $K_{\mathrm{unobs}} \in \{512, 1024, 2048\}$ while fixing $K_{\mathrm{obs}} = 512$.
Our default setting of $K_{\mathrm{unobs}} = 1024$ achieves the best scene consistency and the lowest FVD, while also yielding the highest PSNR and lowest LPIPS among the evaluated configurations.
Increasing the number of unobserved anchors to $2048$ provides no further improvement across the reported metrics, indicating that more anchors do not necessarily lead to better generation performance.

%% file: sec/5_conclusion.tex
\section{Conclusion}
\label{sec:conclusion}
We presented \textit{3D Anchor Attention} for maintaining scene consistency across agents in multi-agent video world models.
By sampling and refining shared 3D anchors, our method guides information exchange between video tokens across agents that correspond to the same 3D regions of the scene.
Experiments on \textit{SharedScene-Bench} demonstrate improved scene consistency in both static and dynamic scenes, with superior visual quality in static scenes.

\paragraph{Limitations and future work.}
Our experiments are limited to two agents, and further evaluation is needed to assess scene consistency and scalability with more agents.
While our model uses reference frames to retain past observations, it does not maintain anchor features as persistent memory across chunks.
Reusing these features as an external 3D memory could allow the model to accumulate scene information and support consistent generation over longer rollouts.
We leave these extensions to future work.

%% file: sec/X_suppl.tex
\clearpage
\section*{Appendix}

\section{Implementation Details}
\label{sec:supp-impl}

We provide implementation details that complement the method described in the main paper.

\subsection{Backbone and Conditioning}
\label{sec:supp-backbone}

\paragraph{Video and reference encoding.}
We use Wan 2.2 TI2V-5B~\cite{wan2025wan} as our video generation backbone and conduct all experiments with two agents.
Its causal VAE encodes the initial frame into one latent frame and temporally downsamples the subsequent frames by a factor of $4$, while applying $16\times$ spatial compression throughout.
Each agent's $49$-frame chunk, consisting of the initial frame $I_0^{(n)}$ and $48$ target frames, is therefore encoded into $f=13$ latent frames.
The four shared history frames and the first frame of each agent's entire rollout are encoded independently as single images, yielding one latent frame per image with spatial compression only.
The joint input therefore contains $32$ latent frames: $26$ from the two agents' chunks, $4$ from the shared history frames, and $2$ from the first frames of the two agents' entire rollouts.
The latents of all reference frames---the initial frames, shared history frames, and first frames---serve as conditioning, while only the target latents are denoised.

\paragraph{Temporal positional encoding.}
To provide temporal context while separating the current chunk from additional reference frames, we assign temporal RoPE~\cite{su2024roformer} indices as
\begin{equation}
\label{eq:supp-temporal-positions}
\Big[
\underbrace{0,1,\ldots,f-1}_{\text{initial+target}}
\;\Big|\;
\underbrace{o}_{\text{first frame}}
\;\Big|\;
\underbrace{2o,2o+1,\ldots,2o+3}_{\text{shared history}}
\Big],
\end{equation}
where $o=31$ is a temporal position offset.
Both agents use the same temporal indices, while the four shared history latents appear only once in the joint input.
Joint self-attention processes all input tokens together.
At the input of each DiT block, we add a learned agent embedding to the tokens belonging to that agent.

\paragraph{Camera conditioning.}
We represent each relative camera pose as a $12$-dimensional vector containing its rotation and normalized translation.
Each DiT block uses two zero-initialized linear adapters to add pose features to its query and key projections.
For camera conditioning, we assign each latent frame the pose of the last RGB frame it represents.
The selected RGB frame indices are $0,4,\ldots,48$.
The history and first-frame latents use the poses of their corresponding RGB frames.

\begin{algorithm}[H]
\caption{Greedy selection of unobserved anchors}
\label{alg:supp-unobserved}
\small
\begin{algorithmic}[1]
\Statex \textbf{Input:} $\mathcal{C}_{\mathrm{valid}}$, $\mathcal{G}(\cdot)$, $K_{\mathrm{unobs}}$
\State $\mathcal{C}\gets\mathcal{C}_{\mathrm{valid}}$; $\mathcal{A}_{\mathrm{unobs}}\gets\varnothing$
\State $m_g\gets0$ for all regions $g$
\While{$|\mathcal{A}_{\mathrm{unobs}}|<K_{\mathrm{unobs}}$ and $\mathcal{C}\neq\varnothing$}
    \State $p^\star\gets\arg\max_{p\in\mathcal{C}}S(p)$
           \Comment{Eq.~\eqref{eq:supp-score}}
    \State $\mathcal{A}_{\mathrm{unobs}}\gets\mathcal{A}_{\mathrm{unobs}}\cup\{p^\star\}$
    \State $m_g\gets m_g+1,\quad\forall g\in\mathcal{G}(p^\star)$
    \State $\mathcal{C}\gets\{p\in\mathcal{C}:\operatorname{ray}(p)\neq\operatorname{ray}(p^\star)\}$
\EndWhile
\State \Return $\mathcal{A}_{\mathrm{unobs}}$
\end{algorithmic}
\end{algorithm}

\subsection{Anchor Sampling}
\label{sec:supp-anchor}

We use a sampling depth range of $[\rho_{\min},\rho_{\max}]=[2,160]$\,m for both observed and unobserved anchors.

\paragraph{Observed anchors.}
We back-project the estimated depths of all agents' initial frames to obtain 3D candidates on observed surfaces.
To distribute anchors across these surfaces, we select candidates using farthest point sampling~\cite{qi2017pointnet++}.
Since the same 3D distance appears smaller in image space for more distant points, we normalize distances by depth to balance coverage across views.
For a candidate $p$ and a previously selected anchor $p'$, we define
\begin{equation}
\label{eq:supp-fps}
\delta(p,p')=\frac{\lVert p-p'\rVert_2}{\zeta(p)},
\end{equation}
where $\zeta(p)$ is the smallest camera-axis depth within the sampling range among the initial and target views whose frustums contain $p$.
At each step, we select the candidate farthest from its nearest selected anchor under this normalized distance.

\paragraph{Unobserved anchors.}
We detail the greedy sampling procedure in Eq.~\ref{eq:anchor_sample} of the main paper.
Starting from the filtered candidate set $\mathcal{C}_{\mathrm{valid}}$ (\cref{sec:anchor_sample}), we select anchors based on their coverage across all agents' target views.

To measure coverage in both image location and depth, we divide the sampling depth range into six logarithmically spaced bins using camera-axis depth in each target view.
For each target token, we define six 3D coverage regions, each spanning a $2\times2$-token-wide image neighborhood centered on the token within one depth bin.
These regions can overlap within and across target views, allowing a candidate to belong to multiple regions.

To cover more regions with a limited number of anchors, we score each candidate by the regions it covers.
Regions containing fewer selected anchors contribute more to the score.
Let $\mathcal{G}(p)$ denote the regions containing candidate $p$ across all agents' target frames.
Its selection score is
\begin{equation}
\label{eq:supp-score}
S(p)=\sum_{g\in\mathcal{G}(p)}\frac{1}{1+m_g},
\end{equation}
where $m_g$ counts previously selected unobserved anchors in region $g$ and is initialized to zero.
At each step, we select the candidate with the highest score and increment $m_g$ for every region containing it, reducing the contribution of those regions to subsequent scores.
We also remove all remaining candidates on the selected anchor's source ray, ensuring at most one anchor per ray.
We repeat this process until $K_{\mathrm{unobs}}$ anchors are selected or no candidates remain.
Algorithm~\ref{alg:supp-unobserved} summarizes the procedure.

\subsection{3D Anchor Attention and Refinement}
\label{sec:supp-attn}

\paragraph{3D Anchor Attention.}
We use anchor features of dimension $d_a=1024$ and an anchor FFN with a hidden dimension of $3072$ and GELU activation.
The attention and FFN layers use pre-layer normalization.
We zero-initialize the output projections of anchor self-attention and anchor-to-video attention.

\paragraph{Anchor refinement.}
At each refinement stage, we combine the anchor feature, source-token feature, current log-depth, and noise-level embedding.
The source-token feature is taken from the corresponding DiT block's output.
We project the source-token feature, current log-depth, and noise-level embedding to dimension $d_a$ and sum them with the anchor feature.
The input projections are shared across stages.

The combined feature is passed to a stage-specific two-layer MLP with a hidden dimension of $1024$ and GELU activation.
We apply $\alpha\tanh(\cdot)$ to its scalar output to obtain the log-depth offset $\Delta u_k^{(r)}$.
We set $\alpha=4.4\approx\log(\rho_{\max}/\rho_{\min})$, allowing a single stage to adjust depth across the sampling range.
The MLP's final linear layer is zero-initialized, so the predicted offset is initially zero.

Following Eq.~\ref{eq:anchor_depth_update}, we add the predicted offset to the current log-depth.
We clamp the result to $[\log\rho_{\min},\log\rho_{\max}]$ and compute the updated anchor position using Eq.~\ref{eq:anchor_ray}.
Subsequent DiT blocks use these positions for anchor--token connections and 3D RoPE~\cite{su2024roformer,heo2024rotary} in anchor self-attention.

During training, the depth loss is applied to the log-depth prediction at each stage (Eq.~\ref{eq:depth_loss}).

\begin{figure*}[t]
    \centering
    \includegraphics[width=\textwidth]{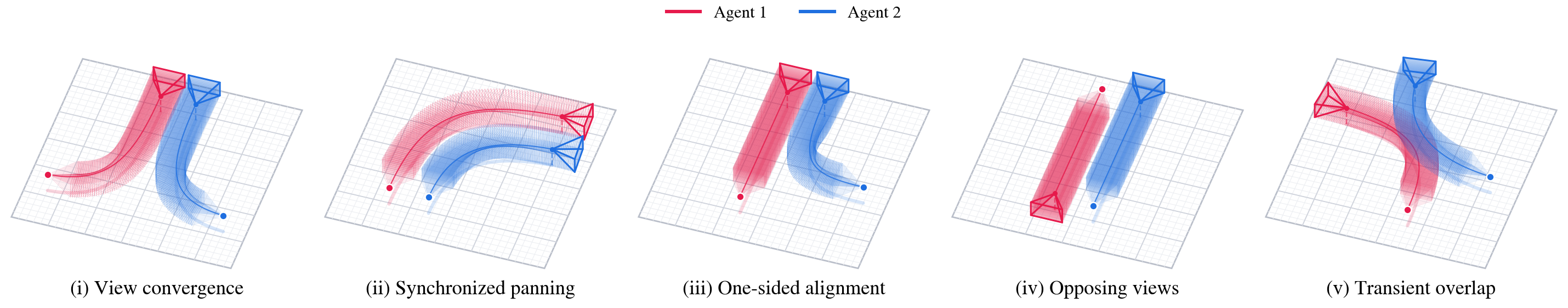}
    \caption{
        \textbf{Camera trajectory configurations in SharedScene-Bench.}
    }
    \label{fig:traj_types}
\end{figure*}

\subsection{Training and Inference Settings}
\label{sec:supp-train}

\paragraph{Optimization.}
We train the query, key, value, and output projections of the backbone's self-attention and text cross-attention layers, together with all newly introduced modules.
All remaining pretrained parameters, including the VAE and text encoder, are frozen.
We use AdamW with $(\beta_1,\beta_2)=(0.9,0.999)$ and zero weight decay.
The learning rates are $10^{-5}$ for the pretrained modules and $10^{-4}$ for the new modules, with a $200$-step linear warm-up followed by a constant schedule.
With a total batch size of $8$, we train for $100{,}000$ steps on the static dataset and fine-tune for another $50{,}000$ steps on the dynamic dataset.
Training uses eight NVIDIA RTX PRO 6000 GPUs with bfloat16 precision and takes approximately five days.
Table~\ref{tab:supp-hparams} summarizes the optimization and generation settings.

\paragraph{Training conditions.}
With probability $0.1$, we fill all reference slots with copies of the agents' current initial frames to simulate the first-chunk setting.
For robustness to errors in generated reference frames, we perturb the initial-frame and history latents as $z_{\mathrm{ref}}\leftarrow0.95z_{\mathrm{ref}}+0.05\epsilon'$, where $\epsilon'\sim\mathcal{N}(0,I)$ is independent Gaussian noise.
The first-frame latents remain clean.
We apply element-wise dropout with probability $0.1$ to the camera pose vectors, sharing the mask between the query and key adapters.
For classifier-free guidance~\cite{ho2022classifier}, we jointly replace both agents' text prompts with empty prompts with probability $0.1$.
We swap the agent order with probability $0.5$.

\paragraph{Inference.}
We use the Euler solver with $50$ denoising steps per chunk and a schedule shift of $5$.
We apply text classifier-free guidance with a scale of $5$.
The unconditional branch uses empty prompts for both agents while retaining the same reference frames, camera poses, and sampled anchors as the conditional branch.

\begin{table}[t]
\centering
\caption{Optimization and generation settings.}
\label{tab:supp-hparams}
\small
\begin{tabular}{@{}ll@{}}
\toprule
Setting & Value \\
\midrule
Optimizer & AdamW \\
Adam coefficients $(\beta_1,\beta_2)$ & $(0.9,0.999)$ \\
Weight decay & $0$ \\
Learning rate: pretrained / new & $10^{-5}$ / $10^{-4}$ \\
Warm-up / subsequent schedule & $200$ steps / constant \\
Gradient clipping & $1.0$ \\
Total batch size & $8$ \\
Training steps: static / dynamic & $100{,}000$ / $50{,}000$ \\
Depth-loss weight $\lambda_{\mathrm{depth}}$ & $0.1$ \\
Denoising steps / guidance scale & $50$ / $5$ \\
\bottomrule
\end{tabular}
\end{table}

\subsection{Baseline Adaptations}
\label{sec:supp-baselines}

\paragraph{Common setup.}
We implement each baseline's multi-agent interaction mechanism on Wan 2.2 TI2V-5B and add our reference-frame conditioning.
All baselines receive the same camera trajectories and text prompts as our model.
For each method, we train the query, key, value, and output projections of the backbone's self-attention and text cross-attention layers, together with its newly introduced modules.
The remaining pretrained parameters are frozen.
Beyond the method-specific adaptations described below, we use the same datasets, training schedule, and inference protocol as our model.

\paragraph{Solaris.}
Solaris~\cite{savva2026solaris} uses joint self-attention for information exchange across agents and learned player embeddings to distinguish them.
We retain this design, jointly processing both agents' target and reference tokens and adding the player embeddings at the input of each DiT block.
We replace its original action conditioning with our camera conditioning.

\paragraph{$\gamma$-world.}
$\gamma$-world~\cite{liu2026gamma} uses sparse hub attention with shared hub tokens and Simplex Rotary Agent Encoding.
We use $8$ shared hub tokens per latent frame, following its default setting.
Under its attention pattern, each agent's tokens attend only to tokens in its own group and the shared hubs, while the hubs attend to the full sequence.
We replace its original action conditioning with our camera conditioning.

\paragraph{MultiWorld.}
MultiWorld~\cite{wu2026multiworld} generates each view independently while sharing a VGGT~\cite{wang2025vggt}-based environment representation through cross-attention.
Its frozen VGGT encoder processes the initial frames from all views at the start of each chunk.
The features are averaged across views and layers and mapped to the backbone dimension using a learned connector.
The resulting context is shared across views, and the outputs of environment and text cross-attention are summed.
We retain this design and replace its original action conditioning with our camera conditioning.

\section{Datasets and Benchmark}
\label{sec:supp-datasets}

\subsection{Dataset Collection}
\label{sec:supp-training-data}

For the static dataset, we select $20$ Unreal Engine 5 (UE5) maps from Fab and construct a navigation mesh (NavMesh) for each map to identify navigable regions.
We automatically select start and goal positions for each of the two agents within these regions and let them follow the planned paths.

\begin{figure*}[t]
    \centering
    \includegraphics[width=\textwidth]{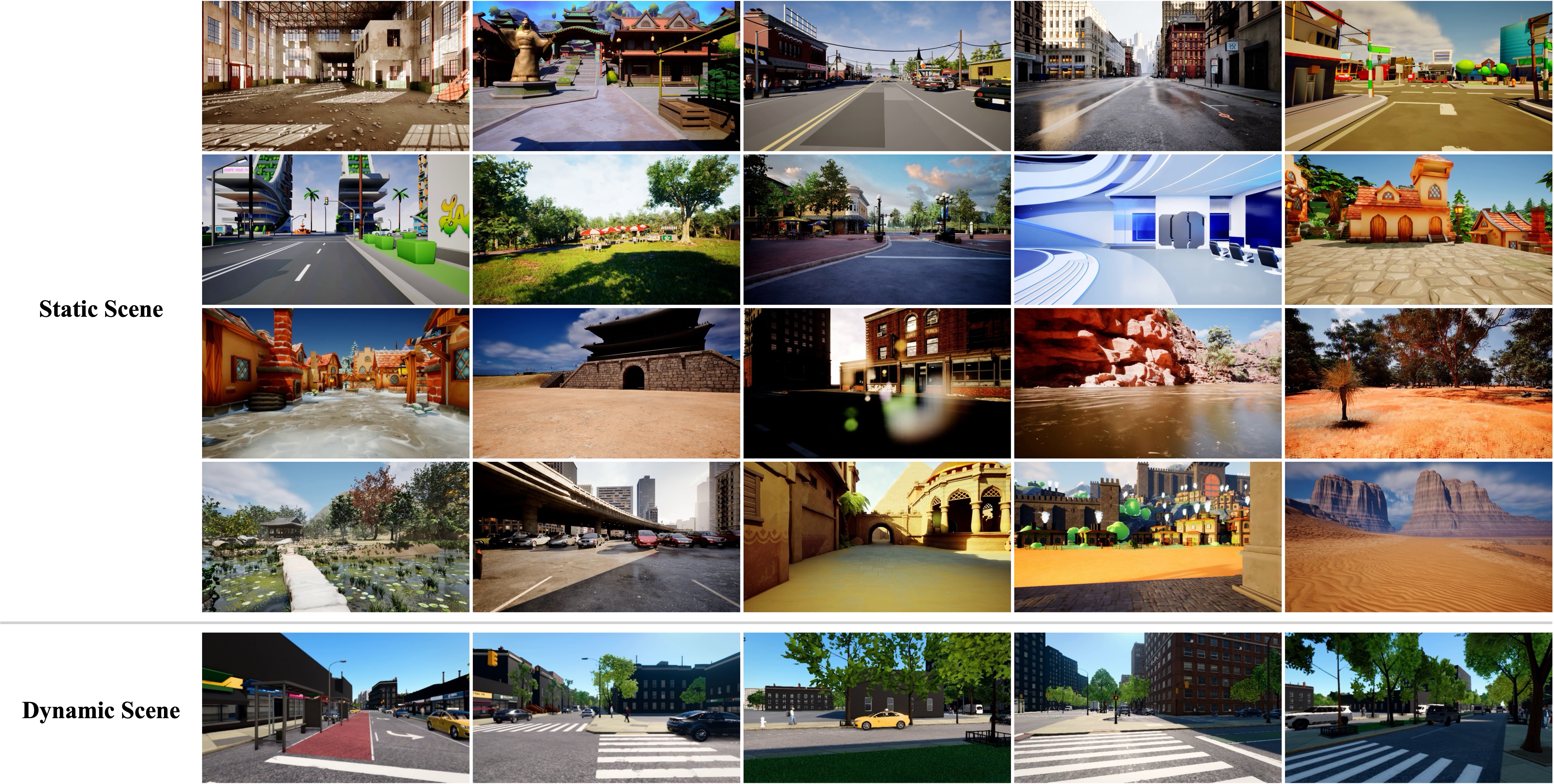}
    \caption{
        \textbf{Examples from our datasets.}
        The top four rows show static scenes spanning indoor spaces, urban environments, and natural landscapes with diverse visual styles.
        The bottom row shows dynamic urban scenes with vehicles and pedestrians.
    }
    \label{fig:dataset_examples}
\end{figure*}

For the dynamic dataset, we use Valdrada~\cite{turkcan2026valdrada}, an urban simulator built around a digital twin of New York City.
We enable vehicles and pedestrians to move autonomously as background actors.
We similarly select start and goal positions automatically for each agent and let them follow the corresponding paths through these dynamic scenes.
\cref{fig:dataset_examples} shows examples from both datasets, illustrating the diversity of scene layouts and visual styles.

In both settings, we vary each agent's viewing direction during navigation and record paired RGB videos with per-frame camera poses.
These paired observations provide training examples for learning to generate consistent content in scene regions visible to both agents.
The static and dynamic datasets contain $4.58$ and $2.90$ million frames, respectively, with both agents included in these counts.
We use Qwen3-VL-8B-Instruct~\cite{bai2025qwen3} to generate text prompts for both training and evaluation.

\subsection{SharedScene-Bench}
\label{sec:supp-benchmark}

We manually design evaluation trajectory pairs in scenes included in the training datasets, using new paths that are not used for training.
\textit{SharedScene-Bench} comprises $126$ static evaluation cases in UE5 maps and $100$ dynamic evaluation cases in Valdrada.
Each case provides an initial frame, a camera trajectory, and a text prompt for each of the two agents.
We evaluate $145$-frame rollouts per agent and report results separately for the static and dynamic settings.

\cref{fig:traj_types} illustrates the five trajectory configurations, which differ in how the agents' viewing directions and view overlap evolve:
\begin{enumerate}
    \renewcommand{\labelenumi}{(\roman{enumi})}
    \item \textbf{View convergence.}
    The agents move toward a common region while their initially different viewing directions gradually align.

    \item \textbf{Synchronized panning.}
    The agents change their viewing directions together while following similar trajectories.

    \item \textbf{One-sided alignment.}
    One agent maintains its viewing direction while the other turns to align with it.

    \item \textbf{Opposing views.}
    The agents follow nearby trajectories while facing opposite directions.

    \item \textbf{Transient overlap.}
    The agents' views overlap briefly as their trajectories cross, before diverging again.
\end{enumerate}

\section{Evaluation Protocols}
\label{sec:supp-evaluation}

\paragraph{Scene consistency.}
For TSED~\cite{yu2023long}, we uniformly sample $24$ frames from each agent's $145$-frame rollout and evaluate synchronized cross-agent pairs.
Following the default TSED settings, we use SIFT~\cite{lowe2004distinctive} matches with a ratio threshold of $0.75$ and compute symmetric epipolar distances using ground-truth camera poses and intrinsics.
A pair is consistent if it has at least $10$ matches and a median distance below $T$ pixels, with $T=4$.
We evaluate only pairs whose ground-truth counterparts satisfy the same criterion.
We compute MEt3R~\cite{asim2025met3r} using its official implementation with DUSt3R~\cite{wang2024dust3r} point maps and DINO~\cite{caron2021emerging} features upsampled by FeatUp~\cite{fu2024featup}.
We use the same sampled frames as for TSED and average the scores computed in both directions.
We evaluate pairs with at least $30\%$ overlap estimated from ground-truth images, using the same selection across methods.
For reprojection error (RPE), we use WorldScore's DROID-SLAM~\cite{duan2025worldscore,teed2021droid,wu2026geometry} evaluation with ground-truth intrinsics for each agent's $145$-frame rollout.

\paragraph{Camera control.}
Following CamI2V~\cite{zheng2024cami2v}, we estimate poses with GLOMAP~\cite{pan2024global} using every third frame and fixed ground-truth intrinsics.
Estimated and ground-truth poses are each expressed relative to their first frame, with translations normalized by the maximum camera-center distance from it.
Rotation and translation errors are separately summed over $16$ evenly spaced frames.

\paragraph{Visual quality.}
We evaluate image and video generation quality using FID~\cite{heusel2017gans} and FVD~\cite{unterthiner2018towards}, respectively, comparing the distributions of generated and ground-truth samples.

\paragraph{Fidelity.}
We evaluate fidelity to the ground-truth videos using frame-wise PSNR, SSIM~\cite{wang2004image}, and LPIPS~\cite{zhang2018unreasonable}, excluding the given initial frames.

\begin{figure*}[t]
    \centering
    \includegraphics[width=\textwidth]{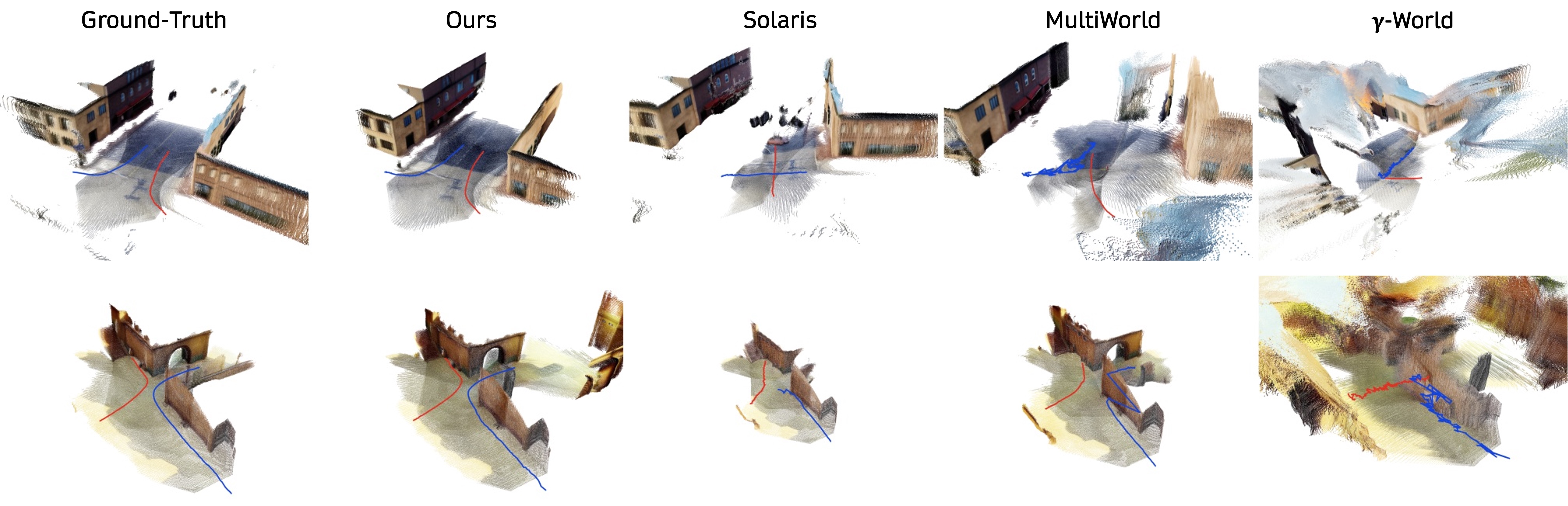}
    \caption{
        \textbf{3D scene reconstruction and camera trajectory estimation.}
        We use DepthAnything 3~\cite{lin2025depth} to reconstruct 3D scenes and estimate camera trajectories from generated videos without providing ground-truth camera poses.
        Red and blue curves denote the two agents' camera trajectories.
        Our results more closely match the ground-truth scene layouts and camera trajectories than those of the baselines.
    }
    \label{fig:supp-3d-recon}
\end{figure*}

\section{Additional Experiments}
\label{sec:supp-additional-experiments}

\subsection{Cross-Agent Correspondence Supervision}
\label{sec:supp-corr-loss}

We further investigate whether supervising cross-agent attention with a correspondence loss can improve scene consistency, as an alternative to explicitly guiding information exchange through 3D Anchor Attention.
We apply this loss to the Joint-only baseline (Solaris~\cite{savva2026solaris}) and our model to evaluate its effectiveness in joint self attention and its additional benefit alongside 3D Anchor Attention.

Following MVTrack4Gen~\cite{lee2026mvtrack4gen}, we supervise attention probabilities between spatially corresponding tokens across agents.
We construct corresponding token pairs across agents using depth estimates from MapAnything~\cite{keetha2026mapanything} and camera poses by back-projecting token centers in one view and projecting them into the other.
We retain pairs that satisfy depth-consistency and cycle-consistency checks and randomly sample up to $1024$ pairs per training sample in both directions, excluding the initial frames.
For each query token, we normalize attention probabilities over tokens in the other agent's temporally aligned video frame.
We average these probabilities across attention heads and minimize
\begin{equation}
\label{eq:supp-corr-loss}
\mathcal{L}_{\mathrm{corr}}
=
-\frac{1}{|\mathcal{P}|}
\sum_{(i,j)\in\mathcal{P}}
\log\left(
\frac{1}{H}\sum_{h=1}^{H}p_h(j\mid i)
\right),
\end{equation}
where $\mathcal{P}$ is the set of corresponding token pairs,
$H$ is the number of attention heads, and $p_h(j\mid i)$ is
the attention probability in head $h$.

We extend the joint objective in \cref{eq:total_loss} as
\begin{equation}
\label{eq:supp-corr-total-loss}
\mathcal{L}_{\mathrm{total}}
=
\mathcal{L}_{\mathrm{flow}}
+
\lambda_{\mathrm{depth}}\mathcal{L}_{\mathrm{depth}}
+
\lambda_{\mathrm{corr}}\mathcal{L}_{\mathrm{corr}},
\end{equation}
where $\lambda_{\mathrm{corr}}=0.01$.
The depth loss is omitted for Solaris.

Following the layer-selection strategy of MVTrack4Gen, we select the attention block with the highest combined score of correspondence accuracy, attention mass, and confidence on validation data.
This selects the $14$th DiT block, which we supervise in both models.
We train each model for $80$k steps without the correspondence loss and add it for the remaining $20$k steps.

The correspondence loss improves attention-level matching.
However, as shown in \cref{tab:corr_loss}, scene consistency and overall generation performance remain similar for both models.
These results suggest that better matching in the supervised attention layer does not necessarily lead to more consistent scene generation.

\definecolor{goodgreen}{RGB}{0,140,60}
\definecolor{badred}{RGB}{200,30,30}
\newcommand{\up}[1]{\,{\scriptsize\textcolor{goodgreen}{(#1)}}}
\newcommand{\dn}[1]{\,{\scriptsize\textcolor{badred}{(#1)}}}
\newcommand{\eq}[1]{\,{\scriptsize\textcolor{gray}{(#1)}}}

\begin{table}[t]
    \centering
    \footnotesize
    \setlength{\tabcolsep}{2pt}
    \caption{
        \textbf{Effect of cross-agent correspondence supervision.}
        We compare Solaris and our model with and without the correspondence loss on static scenes in \textit{SharedScene-Bench}.
        All variants are evaluated at $100{,}000$ training steps.
        Parentheses show the change from the variant without $\mathcal{L}_{\mathrm{corr}}$
        (\textcolor{goodgreen}{green}: better, \textcolor{badred}{red}: worse).
    }
    \label{tab:corr_loss}
    \resizebox{\columnwidth}{!}{
    \begin{tabular}{@{}l*{6}{c}@{}}
        \toprule
        & \multicolumn{2}{c}{Scene consistency}
        & \multicolumn{2}{c}{Visual quality}
        & \multicolumn{2}{c}{Fidelity} \\
        \cmidrule(lr){2-3}
        \cmidrule(lr){4-5}
        \cmidrule(lr){6-7}
        Variant
        & TSED $\uparrow$
        & MEt3R $\downarrow$
        & FVD $\downarrow$
        & FID $\downarrow$
        & PSNR $\uparrow$
        & LPIPS $\downarrow$ \\
        \midrule
        Joint-only
        & 0.277 & 0.379 & 93.69 & 17.82 & 11.99 & 0.474 \\
        \quad + $\mathcal{L}_{\mathrm{corr}}$
        & 0.280\up{+0.003}
        & 0.358\up{$-$0.021}
        & 87.66\up{$-$6.03}
        & 18.44\dn{+0.62}
        & 12.12\up{+0.13}
        & 0.469\up{$-$0.005} \\
        \midrule
        Ours
        & 0.742 & 0.297 & 67.00 & 15.69 & 14.70 & 0.339 \\
        \quad + $\mathcal{L}_{\mathrm{corr}}$
        & 0.731\dn{$-$0.011}
        & 0.297\eq{$\pm$0.000}
        & 70.28\dn{+3.28}
        & 15.89\dn{+0.20}
        & 14.48\dn{$-$0.22}
        & 0.346\dn{+0.007} \\
        \bottomrule
    \end{tabular}
    }
\end{table}

\subsection{Qualitative Results}
\label{sec:supp-qualitative}

\paragraph{3D reconstruction.}
We further examine geometric consistency by using Depth Anything 3~\cite{lin2025depth} to reconstruct 3D scenes and estimate camera trajectories from generated videos, without providing ground-truth camera poses.
As shown in Fig.~\ref{fig:supp-3d-recon}, reconstructions from our videos more closely match the ground-truth scene layouts, preserving the relative arrangement of buildings and walls.
The estimated camera trajectories also more closely match the shape and relative placement of the two agents' ground-truth paths, while the baselines exhibit distorted geometry or irregular trajectories.
These results support the geometric consistency of our generated videos in both scene structure and camera motion.

\paragraph{Comparisons with baselines.}
\label{sec:supp-qualitative-comparisons}

\begin{figure*}[p]
    \centering
    \includegraphics[width=\textwidth]{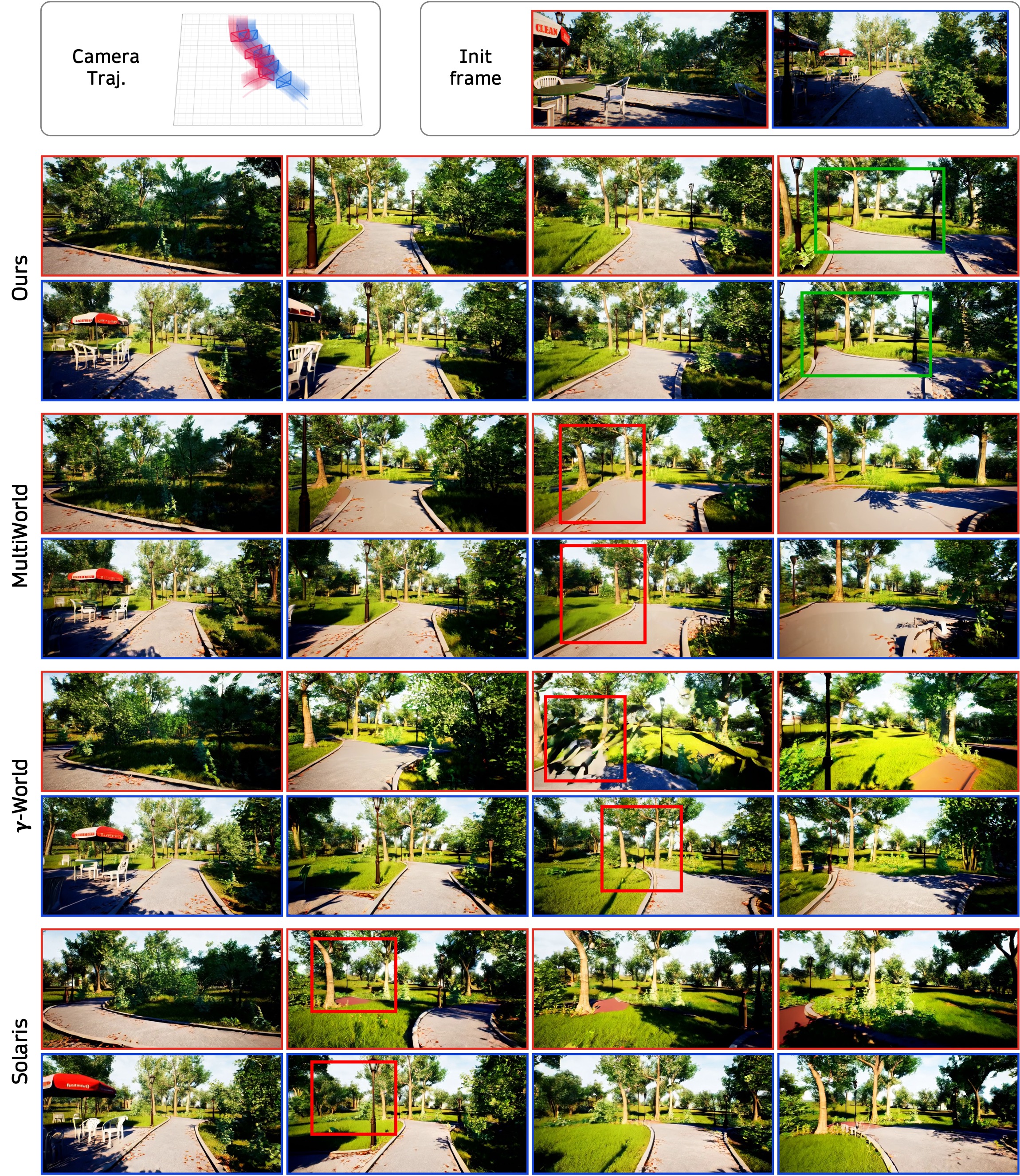}
    \caption{
        \textbf{Qualitative comparisons in static scenes.}
        All methods use the same initial frames, camera trajectories, and text prompts.
        For each method, the two rows show synchronized frames from the two agents, distinguished by red and blue borders, with time progressing from left to right.
        Red boxes highlight cross-agent inconsistencies in scene structure and appearance in the baselines, while green boxes highlight consistent shared regions generated by our model.
    }
    \label{fig:supp-quali-comp-static}
\end{figure*}

\begin{figure*}[p]
    \centering
    \includegraphics[width=\textwidth]{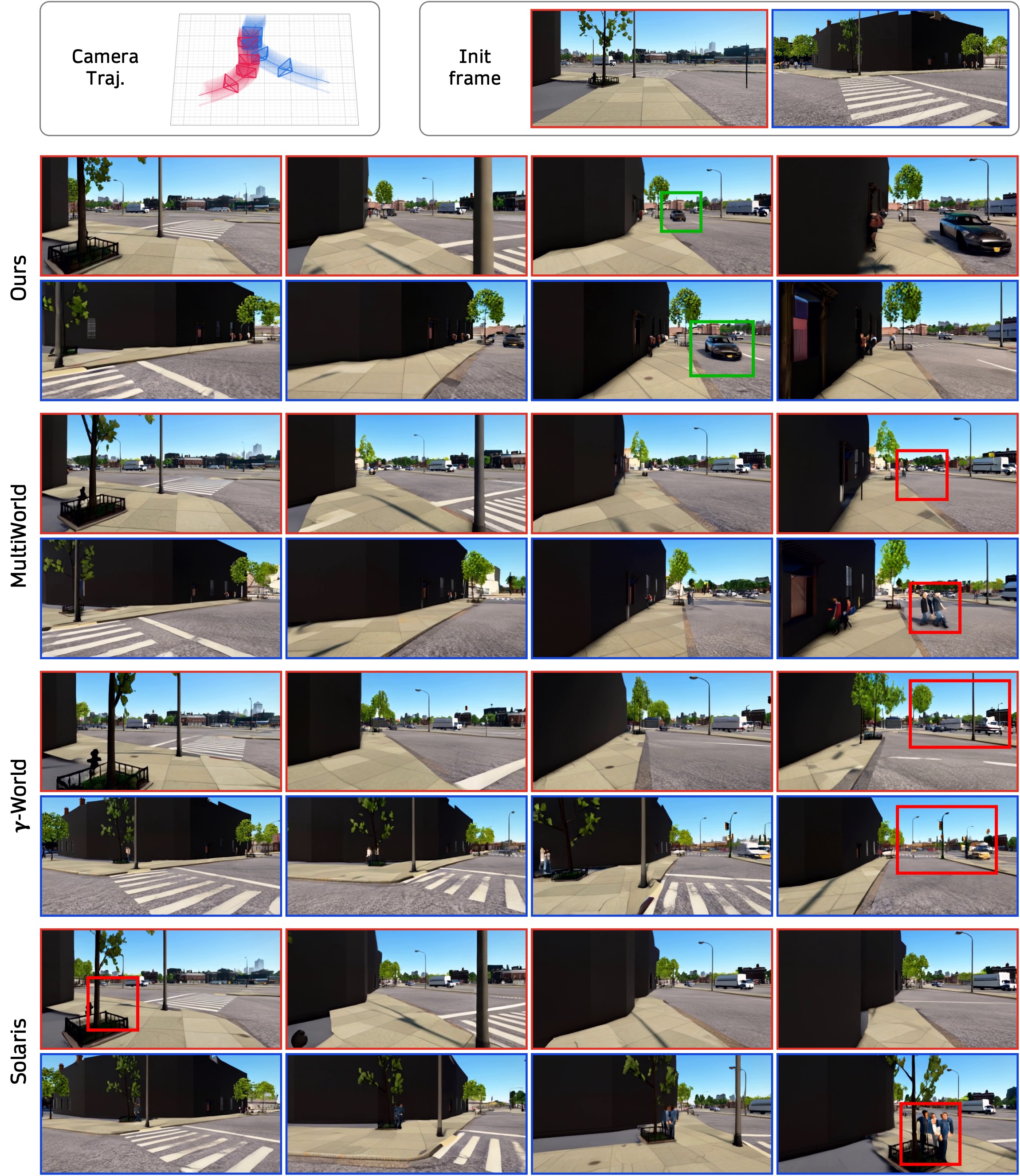}
    \caption{
        \textbf{Qualitative comparisons in dynamic scenes.}
        All methods use the same initial frames, camera trajectories, and text prompts.
        For each method, the two rows show synchronized frames from the two agents, distinguished by red and blue borders, with time progressing from left to right.
        Red boxes highlight cross-agent inconsistencies in the baselines, including differences in object appearance and presence, while green boxes highlight a vehicle generated consistently across agents by our model.
    }
    \label{fig:supp-quali-comp-dynamic}
\end{figure*}

Fig.~\ref{fig:supp-quali-comp-static} and~\ref{fig:supp-quali-comp-dynamic} present additional qualitative comparisons with MultiWorld, $\gamma$-world, and Solaris in static and dynamic scenes, respectively.
All methods use the same initial frames, camera trajectories, and text prompts.
We show synchronized frames from both agents as their viewpoints change.
In static scenes, our model better preserves the appearance and spatial arrangement of shared scene elements, such as trees and paths.
In dynamic scenes, it also generates moving objects more consistently across agents, as illustrated by the vehicle highlighted in green.
The baselines exhibit differences in scene structure or object appearance and presence across agents.

\begin{figure*}[p]
    \centering
    \includegraphics[width=0.94\textwidth]{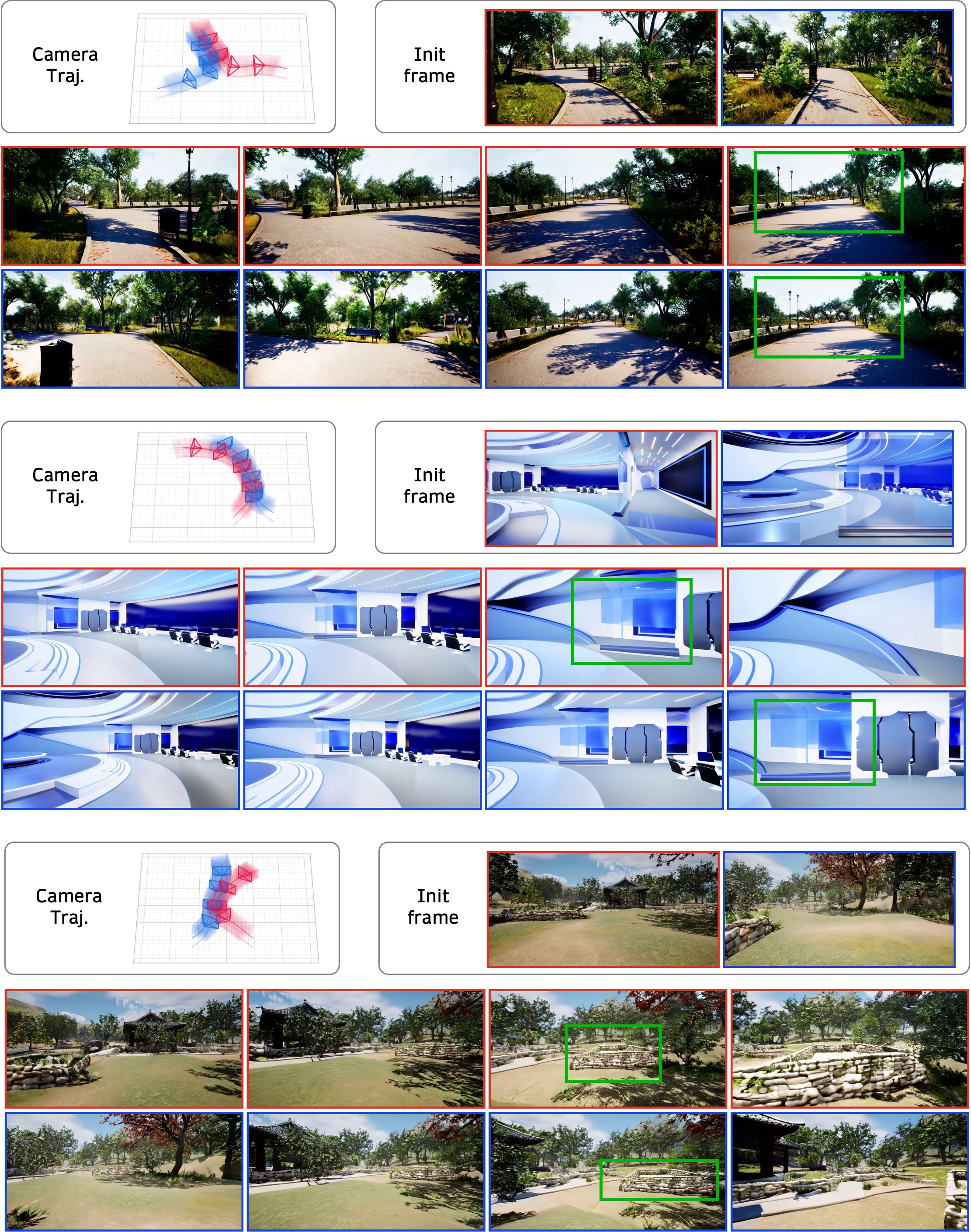}
    \caption{
        \textbf{Additional generations in static scenes.}
        Each example shows the camera trajectories, initial frames, and generated frames of both agents.
        Red and blue borders distinguish the agents, with synchronized frames arranged in two rows and time progressing from left to right.
        Green boxes highlight consistent scene structures across their views.
    }
    \label{fig:supp-quali-static}
\end{figure*}

\begin{figure*}[p]
    \centering
    \includegraphics[width=0.94\textwidth]{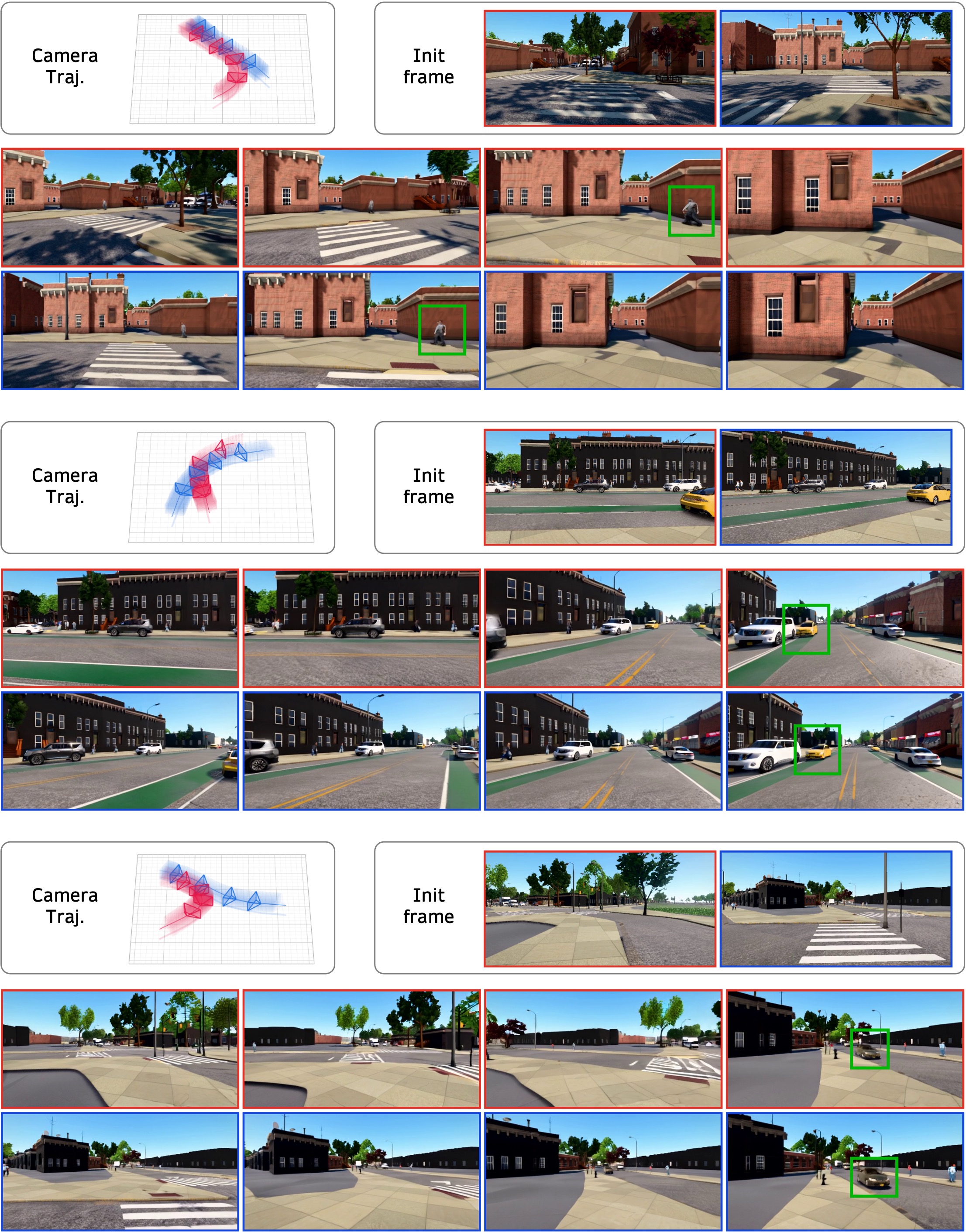}
    \caption{
        \textbf{Additional generations in dynamic scenes.}
        Each example shows the camera trajectories, initial frames, and generated frames of both agents.
        Red and blue borders distinguish the agents, with synchronized frames arranged in two rows and time progressing from left to right.
        Green boxes highlight corresponding pedestrians and vehicles across their views.
    }
    \label{fig:supp-quali-dynamic}
\end{figure*}

\paragraph{Additional generations.}
\label{sec:supp-additional-generations}
Fig.~\ref{fig:supp-quali-static} and~\ref{fig:supp-quali-dynamic} show additional paired rollouts from our model in static and dynamic scenes with different camera trajectories.
We present synchronized frames from both agents, including views of regions not visible in their initial frames.
The static examples illustrate consistent scene appearance and structure across viewpoints, while the dynamic examples also show corresponding pedestrians and vehicles across agents' views.

\begin{table}[t]
    \centering
    \caption{
        \textbf{Generalization to unseen scenes.}
        We evaluate on $134$ cases from $32$ Blender maps not used for training.
        All models use $20$ training maps, except Ours$^\dagger$, which uses $59$.
        All models are trained for $100{,}000$ steps.
        Best and second-best results among models trained on $20$ maps are shown in bold and underlined, respectively.
    }
    \label{tab:supp-unseen-scenes}
    \setlength{\tabcolsep}{3pt}
    \resizebox{\columnwidth}{!}{%
        \begin{tabular}{l cc cc cc}
            \toprule
            \multirow{2}{*}{Method}
            & \multicolumn{2}{c}{Scene consistency}
            & \multicolumn{2}{c}{Visual quality}
            & \multicolumn{2}{c}{Fidelity} \\
            \cmidrule(lr){2-3}
            \cmidrule(lr){4-5}
            \cmidrule(lr){6-7}
            & TSED$\uparrow$ & MEt3R$\downarrow$
            & FVD$\downarrow$ & FID$\downarrow$
            & PSNR$\uparrow$ & LPIPS$\downarrow$ \\
            \midrule
            Solaris~\cite{savva2026solaris}
            & \underline{0.107} & \underline{0.440}
            & 113.7 & 24.10
            & 12.89 & 0.501 \\
            $\gamma$-world~\cite{liu2026gamma}
            & 0.050 & 0.532
            & 113.5 & 26.34
            & 12.92 & 0.507 \\
            MultiWorld~\cite{wu2026multiworld}
            & 0.078 & 0.464
            & \textbf{98.8} & \textbf{21.25}
            & \underline{13.77} & \underline{0.455} \\
            Ours
            & \textbf{0.643} & \textbf{0.314}
            & \underline{103.7} & \underline{22.91}
            & \textbf{14.86} & \textbf{0.376} \\
            \midrule
            Ours$^\dagger$
            & \textbf{0.652} & \textbf{0.308}
            & \textbf{72.3} & \textbf{17.73}
            & \textbf{16.66} & \textbf{0.339} \\
            \bottomrule
        \end{tabular}%
    }
\end{table}

\subsection{Generalization to Unseen Scenes}
\label{sec:supp-unseen-scenes}

Our main evaluation uses new camera trajectories in scenes included in the training data.
We further evaluate generalization to unseen scenes and examine the effect of expanding the training dataset.

\paragraph{Training data and protocol.}
We expand the static training dataset from $20$ to $59$ maps by collecting paired videos and camera poses from $39$ additional Blender maps using the same collection procedure.
We train our model on the expanded dataset for $100{,}000$ steps with the same initialization and training settings as the original model.
The two versions therefore differ only in their training data.

\paragraph{Unseen-scene evaluation.}
We construct an evaluation set of $134$ cases from $32$ Blender maps excluded from both training datasets.
The cases cover the same five trajectory types as SharedScene-Bench: view convergence, synchronized panning, one-sided alignment, opposing views, and transient overlap (\cref{sec:supp-benchmark}).
We use the same rollout length, inference settings, and evaluation metrics as in the main experiments.

\paragraph{Quantitative results.}
Table~\ref{tab:supp-unseen-scenes} compares models trained on the original $20$ maps and separately reports our model trained on $59$ maps, denoted by Ours$^\dagger$.
Under the same training data conditions, our model achieves the highest TSED and lowest MEt3R, indicating stronger cross-agent scene consistency in unseen scenes.
It also achieves the best PSNR and LPIPS.
Expanding the training dataset further improves all reported metrics, with particularly pronounced gains in visual quality and fidelity.
These results suggest that broader training-scene coverage improves generalization while preserving strong cross-agent scene consistency.

\begin{figure*}[p]
    \centering
    \includegraphics[width=0.94\textwidth]{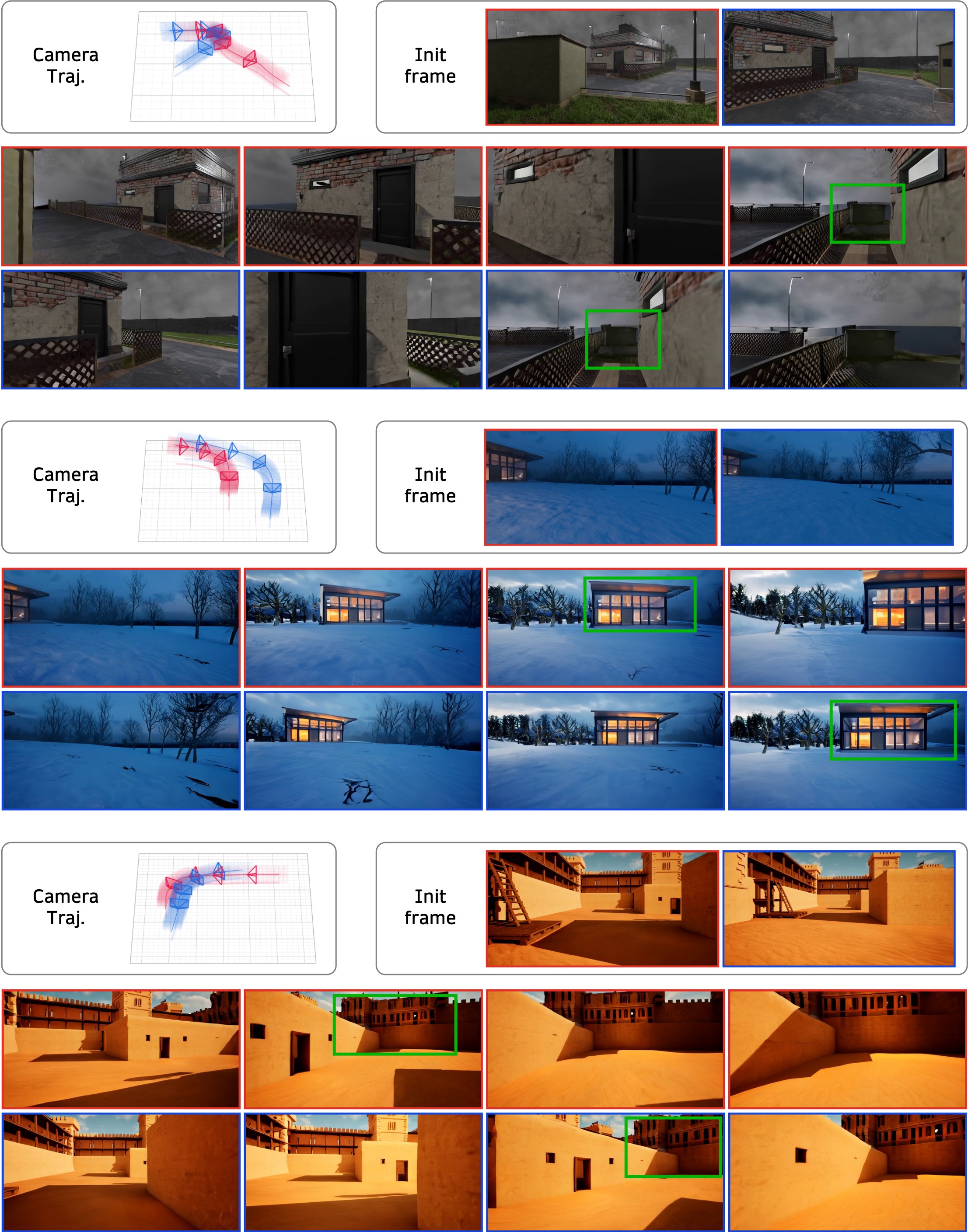}
    \caption{
        \textbf{Qualitative results in unseen scenes.}
        Each example shows the camera trajectories, initial frames, and generated frames of both agents in a scene excluded from training.
        Red and blue borders distinguish the agents, with synchronized frames arranged in two rows and time progressing from left to right.
        Green boxes highlight consistent scene structures across their views.
    }
    \label{fig:supp-quali-unseen}
\end{figure*}

\paragraph{Qualitative results.}
Fig.~\ref{fig:supp-quali-unseen} shows paired rollouts in unseen scenes generated by our model trained on the expanded $59$-map dataset.
The generated videos maintain consistent scene content across agents as their viewpoints change, demonstrating generalization beyond the training scenes.

